# Fine-Tuning a Pretrained Actigraphy Transformer for Interpretable Mild Cognitive Impairment Classification

Vasileios Klearchos Chatzitolios[1], Eleni Panagiotopoulou[1,8], Alberto Moreno[1], Eva Ntanasi[2], Eirini Mamalaki[2,3], Christopher Papandreou[4,5], Nikolaos Scarmeas[2,6], Elias S. Manolakos[1,7,8]

[1] Department of Informatics and Telecommunications, National and Kapodistrian University of Athens, Panepistimioupolis, Ilissia, 16122 Athens, Greece
[2] 1st Department of Neurology, Aiginition Hospital, Medical School, National and Kapodistrian University of Athens, Athens, Greece
[3] Department of Nutrition and Dietetics, Harokopio University, Athens, Greece
[4] Department of Nutrition and Dietetics Sciences, School of Health Sciences, Hellenic Mediterranean University, 72100 Crete, Greece.
[5] Clinical and Epidemiological Neuroscience (NeuroÈpia), Institut d'Investigació Sanitària Pere Virgili (IISPV), 43204 Reus, Spain.
[6] Department of Neurology, Columbia University, New York, NY, USA
[7] Bouvé College of Health Sciences, Northeastern University, Boston, MA, USA
[8] Archimedes AI Unit, Athena Research Center, Artemidos 6 & Epidavrou, Marousi, 15125 Athens, Greece

**Corresponding author**

Elias S. Manolakos

Department of Informatics and Telecommunications, National and Kapodistrian University of Athens, Panepistimioupolis, Ilissia, 16122 Athens, Greece

Email: eliasm@di.uoa.gr

# Abstract

Mild cognitive impairment (MCI) is a prodromal stage of dementia for which scalable, low-burden assessment tools remain limited. Wrist actigraphy captures circadian rest–activity patterns associated with cognitive status, yet machine learning approaches based on hand-crafted actigraphy features have achieved only modest MCI discrimination (AUC ≈ 0.70). We investigated whether an actigraphy foundation model could perform comparably without feature engineering and whether its learned representations could be interpreted in terms of circadian patterns relevant to MCI. We fine-tuned the Pretrained Actigraphy Transformer (PAT), pretrained on 29,307 NHANES participants, for binary classification of cognitively normal (NC) versus MCI subjects using six-day wrist-actigraphy recordings from 150 clinically characterized participants in the ALBION cohort. Two fine-tuning strategies were evaluated: a frozen encoder and ULMFiT-style partial adaptation. The model achieved an AUC of approximately 0.70 and a Matthews Correlation Coefficient of approximately 0.49, comparable to feature-engineered baselines evaluated on the same cohort. We used an interpretability framework including Integrated Gradients with a fold-specific healthy-control baseline, learned attention pooling, and occlusion analysis to reveal a polarity-switching circadian sensitivity profile in which both elevated nocturnal activity and daytime hypoactivity contributed toward MCI classification. Partial encoder adaptation refined these representations without substantially altering their temporal organization. As a single-cohort proof of concept, these findings demonstrate that pretrained actigraphy representations transfer to MCI classification and provide interpretable insight into the temporal features underlying deep learning model predictions.

# Keywords

Mild Cognitive Impairment; Actigraphy; Pretrained Actigraphy Transformer; Circadian rhythm; Interpretable AI; transfer learning

# 1. Introduction

Mild Cognitive Impairment (MCI) is a transitional stage between healthy aging and dementia, impacting approximately 15-20% of adults over the age of 60. This makes it a common condition that clinicians encounter. MCI progresses to dementia at an annual rate of 8 to 15%. Therefore, early identification and intervention can facilitate timely clinical management and may help delay the progression to Alzheimer’s disease (1). In addition, participants whose MCI is the result of underlying Alzheimer's disease are candidates for the recently approved disease modifying anti-amyloid monoclonal antibodies lecanemab (2) and donanemab (3).

Current MCI screening methods depend on neuropsychological assessments and clinician evaluations. These approaches are subjective, resource-intensive, and poorly suited for population-level or longitudinal monitoring, providing only a snapshot of cognitive status at a specific moment (4–6). Therefore, objective, low-burden digital biomarkers that can be measured continuously and unobtrusively in real-world settings are needed to enable earlier, more scalable detection of cognitive decline.

Wrist-worn actigraphy offers a promising avenue for addressing this gap, providing objective, continuous, and unobtrusive measurements of rest-activity patterns over days to weeks while imposing minimal participant burden (6,7). Unlike neuropsychological batteries, actigraphy operates passively in the participant’s natural environment and captures behavior across multiple days using validated medical-grade wearable devices. A growing body of epidemiological evidence supports the clinical relevance of actigraphy-derived circadian features: disrupted rest-activity rhythms, including reduced amplitude, increased fragmentation, altered acrophase, daytime napping, and blunted sleep-wake transitions, have been associated with cognitive decline and elevated risk of MCI and dementia in large prospective cohorts (8–10). These findings suggest that the circadian activity profile encodes information relevant to cognitive status. Nevertheless, most of this evidence comes from population-level statistical associations between actigraphy-derived features and cognitive outcomes, rather than from classification models that discriminate MCI from normal cognition (NC) subjects.

Some prior studies have attempted to bridge this gap by applying classical machine learning (ML) to actigraphy-derived features for binary classification of NC vs MCI. Li et al. reported an AUC of approximately 0.60 using hand-crafted wrist actigraphy features (11), and Liu et al. reported models based on physiological features, including actigraphy-derived activity measures, among others, performed in the 0.62–0.65 AUC range (12). These results suggest that scalar manually derived activity features capture only a partial representation of the discriminative information present in the raw signal. The complex non-linear relationship between circadian activity patterns and cognitive status, and the subtlety of the signal, seem to place a ceiling on the performance of classical ML for actigraphy-based cognitive classification (13).

Addressing the mismatch between the richness of continuous wearable time-series data and the simplified representations used in traditional pipelines requires models that can learn directly from raw temporal signals and capture long-range dependencies without the need for manual feature engineering. Recent advances in representation learning and large-scale pretraining motivate the use of deep learning for MCI detection from actigraphy. These approaches have been shown to overcome similar performance ceilings in wearable health tasks, with foundation models achieving consistent gains over classical baselines (14,15).

Foundation models for wearable data learn general temporal representations through self-supervised pretraining on large cohorts and can be adapted for clinical tasks without the need for manual feature engineering (16). In this study, we utilize the Pretrained Actigraphy Transformer (PAT) (17) which was pretrained on a US cohort of 29,307 NHANES participants. This model has been validated for outcomes related to depression, sleep, and substance use, achieving state-of-the-art performance even in data-limited settings (17).

Despite its promising applications for mental health outcomes, PAT has not yet been used to detect cognitive impairment, a more challenging area for transfer learning for several reasons. The circadian signature associated with MCI is subtler than those targeted in previous PAT applications (17) and obtaining clinician-confirmed diagnoses is resource-intensive, which in practice constrains the size of available labeled cohorts. Furthermore, the distinction between MCI and normal aging is naturally gradual rather than clear-cut, which complicates classification. Before this study, the performance of PAT’s representations in this area had not been evaluated.

In this work, we fine-tuned PAT for binary NC vs. MCI classification using six-day wrist actigraphy recordings and evaluated two Pareto-optimal fine-tuning strategies: a fully frozen encoder and a partially adapted encoder trained in a ULMFiT manner (18) in a controlled comparison of both performance and interpretability. We have addressed four research questions: Do PAT representations transfer to MCI detection? (RQ1); how does the fine-tuning strategy affect classification performance and learned representations? (RQ2); which temporal patterns drive model decisions? (RQ3); does learned attention pooling provide a reliable proxy for temporal feature importance? (RQ4). To address RQ3 and RQ4, we introduced a multi-method interpretability framework for deep learning that combines learned attention pooling, Integrated Gradients (19) and model-agnostic occlusion (20).

This work makes three main contributions. First, to our knowledge, it demonstrates that pretrained actigraphy representations can be transferred to classify clinician-diagnosed NC versus MCI. These results are comparable to the best classical machine-learning baselines and outperform deep learning models trained on the same data, all without hand-crafted features. Second, we show that partial encoder adaptation using a ULMFiT-style fine-tuning approach creates more efficient internal representations than a frozen-encoder baseline. This is evidenced by lower gradient amplitudes and narrower attribution confidence bands. Third, we introduce an Integrated Gradients decomposition that distinguishes model sensitivity from input differences and uncovers a polarity-switching circadian sensitivity profile. This is the key interpretability finding of the study, supported by convergent evidence from attention pooling and occlusion analysis.

# 2. Materials and Methods

## 2.1 Study Cohort and Actigraphy Data

Participants were recruited from the memory clinic at Aiginition Hospital, University of Athens, as part of the ALBION cohort study (21–23), ensuring a well-characterized clinical population.

Mild Cognitive Impairment (MCI) diagnoses were established by a consensus of experienced clinicians who were blinded to all actigraphy-derived measures to prevent potential bias in the clinical assessment. The diagnostic evaluation was conducted within a ±90-day window relative to the actigraphy recording, minimizing temporal discrepancies between objective measurements and clinical status. MCI classification followed the widely accepted Petersen criteria (24). Subjects with dementia were excluded from the study using both the DSM-IV-TR(25) and the NINCDS-ADRDA (26) criteria.

Before their initial visit, study participants were instructed to wear either an Actiwatch 2 (Philips Respironics) (27) or a MotionWatch (CamNtech)(28) device on their non-dominant wrist continuously for 7 consecutive days. This allowed for the monitoring of their rest and activity patterns. Raw activity data were collected at device-specific temporal resolutions: 15-second epochs for the Actiwatch 2 and 30-second epochs for the MotionWatch.

To maintain consistency across recordings and align with PAT's pretraining configuration, all time series data were resampled to a common 1-minute resolution. The recordings were aligned to start at midnight on the second recording day and were truncated to cover a full 6 days (8640 minutes); all subsequent analyses therefore refer to clock time. Truncation provided fixed-length inputs for model training while preserving the underlying circadian structure of the signals. Minor gaps in the time series were addressed with linear interpolation, applied in both forward and backward directions to ensure signal continuity and avoid distortion from large-scale imputation.

Following quality control procedures, recordings with excessive non-wear time or insufficient recording duration were excluded to ensure data reliability and comparability across participants. The final cohort comprised 150 individuals, including 98 cognitively normal (NC) participants and 52 individuals diagnosed with Mild Cognitive Impairment (MCI). The mean age of the cohort was 64.3 years (SD = 9.76 years), with an age range of 41 to 88 years, reflecting a population representative of adults typically assessed in memory clinic settings. Participants in the MCI group (mean age $69.33 \pm 9.34$) were older than those in the NC group (mean age $61.61 \pm 8.98$). The cohort comprised 82 female (54.7%) and 68 male (45.3%) participants.

## 2.2 PAT Architecture and Fine-Tuning

We used the published PAT-Large model (17), which consists of a patch-embedding layer followed by a four-layer transformer encoder. Each transformer layer has 12 attention heads and produces 96-dimensional embeddings, yielding approximately 2 million parameters in total. The patch-embedding layer segments each 8,640-minute actigraphy recording into 960 consecutive, non-overlapping 9-minute segments, which are then linearly projected into 96-dimensional token representations. After incorporating sinusoidal positional encodings, the sequence of 960 token embeddings is fed into the transformer encoder. This encoder was pretrained via masked patch reconstruction on actigraphy data from 29,307 NHANES participants and is publicly available[1].

We appended a classification head to the encoder, consisting of a learned attention pooling mechanism(29) that aggregates the 960 patch embeddings into a single fixed-length representation.

[1] https://github.com/njacobsonlab/Pretrained-Actigraphy-Transformer

A shared linear projection maps each 96-dimensional patch embedding to a scalar logit, and softmax normalization across the sequence yields a set of non-negative weights that sum to one. The attention weights are also retained for downstream interpretability analyses. The pooled representation is computed as the weighted sum of the patch embeddings, yielding a single 96-dimensional vector. This representation is passed through a fully connected layer (64 units, GELU activation (30)), followed by dropout (31) ($p = 0.3$), and a sigmoid output unit that produces the probability of MCI.

We conducted a curated configuration search across four dimensions: classification head architecture (pooling strategy, hidden layer size, activation function, dropout rate, and normalization), training strategy (encoder freezing depth and unfreezing schedule), optimization (optimizer, learning rate, weight decay, and learning rate schedule), and data preprocessing (input scaling, augmentation, and class weighting). We used stratified 5-fold cross-validation, with class proportions preserved across splits, early stopping based on validation AUC (patience = 50 epochs), and fitted all preprocessing steps exclusively on the training partition of each fold to avoid data leakage. To identify potentially clinically viable configurations, the results were filtered using minimum performance thresholds applied to median metrics across folds: median recall (sensitivity) $\geq 0.60$, median specificity $\geq 0.70$, and a lower 95% confidence interval (CI) for recall $\geq 0.50$. The latter ensured that a subset of favorable folds did not drive recall.

## 2.3 Comparison with Baseline Models

Two baseline model categories were assessed using the same 5-fold splits as PAT fine-tuned models: 1) end-to-end deep learning models from the original PAT study (17)—a 1D CNN and an LSTM trained on the raw, standardized 8640-point actigraphy sequence—and 2) four classical machine learning setups, Logistic Regression and LightGBM, with or without participant age. These were selected as Pareto-optimal solutions from a previous sweep on the same cohort done as part of ongoing work at the Biomedical Data Science and Engineering, Manolakos Lab, University of Athens, utilizing 17 handcrafted actigraphy features: multi-cosinor harmonic coefficients 1-4 (32), and non-parametric circadian rhythm indices (33), employed with fold-local MRMR (34) feature selection, standardization (zero mean, unit variance), and class balancing. Since participant age was not included in PAT inputs, this allowed evaluation of actigraphy’s standalone predictive power; age-augmented classical ML baselines were also included to gauge the added value of demographic information. The 17 handcrafted actigraphy features are divided into two groups: (a) twelve multi-cosinor features, including amplitude, acrophase, and mesor for each of the four multi-cosinor models fit (combining 1 to 4 cosine components) that describe the periodic structure of the circadian activity rhythm; and (b) five non-parametric features, i.e. Interdaily Stability (IS), Intradaily Variability (IV), least active 5-hour mean (L5), most active 10-hour mean (M10), and relative amplitude (RA), which assess rhythm regularity, fragmentation, and the contrast between rest and activity periods.

## 2.4 Multi-Method Interpretability Framework

All interpretability analyses were performed using strictly out-of-sample predictions to maintain methodological rigor and prevent bias. We divided the dataset into five stratified folds, ensuring class proportions remain consistent across splits. For each fold, the model was trained solely on the other four folds. The NC-only baseline for Integrated Gradients was calculated from NC subjects within the training set, and all interpretability metrics, such as pooled attention weights,

IG attributions, and occlusion scores, were derived by applying the fold's model to its designated validation subjects. No individual contributed to both training and interpretability analysis of their predictions. The interpretability results from all five folds were then combined to generate population-level circadian attribution estimates, ensuring that the reported patterns truly reflect generalization rather than memorization of the training data.

### 2.4.1 Learned Attention Pooling Analysis

We examined the learned attention pooling mechanism (Section 2.2) as a source of model interpretability by extracting the softmax-normalized weights $a_i$ assigned to each of the $N = 960$ temporal patches per subject:

$$a_i = \frac{\exp(w^T x_i)}{\sum_{j=1}^{N} \exp(w^T x_j)}, \qquad \sum_{i=1}^{N} a_i = 1$$

Where $x_i \in \mathbb{R}^{96}$ is the $i$-th patch embedding and $w$ is a learned projection vector shared across patches. Since the pooled representation $z = \sum_i a_i x_i$ is a convex combination of patch embeddings, $a_i$ quantifies each patch’s direct contribution to the representation the classifier acts on, and we interpret elevated $a_i$ as indicating temporal regions the model relied more heavily on for its prediction.

We extracted the softmax-normalized weights of the N=960 temporal patches from the pooling layer for each subject. To achieve minute-level detail, we upsampled these weights by repeating each patch value over its 9-minute duration. Next, we combined data from six recording days to create a single 24-hour circadian profile for each subject. This was done by averaging the upsampled minute-level weights at the same clock time across all days, resulting in a 1,440-point profile that shows the mean pooled attention over the course of a day for each subject. We then averaged these individual profiles across subjects within each class to generate class-level pooled attention curves, allowing us to compare differences between classes. For visualization, we applied a 30-minute circular moving average to these class-level profiles. To verify the reliability of this six-day aggregation, we examined the variability in pooled attention profiles from day to day, confirming that pooled attention patterns were consistent across recording days before averaging (see Supplementary Fig. S3).

### 2.4.2 Integrated Gradients

We used Integrated Gradients (IG) (19) to quantify feature attributions along the input time series. The IG attribution for input $x$ is defined as:

$$IG_i(x) = (x_i - x_i') \int_0^1 \frac{\partial F\left(x' + \alpha(x - x')\right)}{\partial x_i} \, d\alpha$$

where $x_i$ denotes the minute $i$ of the subject’s scaled actigraphy input, $x_i'$ is a fold-specific baseline input, $F(\cdot)$ is the model’s predicted probability of MCI, and $\alpha$ parameterizes the straight-line interpolation path from baseline to input. We approximated the integral numerically using the trapezoidal rule, 100 interpolation steps. The baseline $x'$ is defined as the mean actigraphy signal of cognitively normal (NC) subjects in the training set for each cross-validation fold, standardized (z-score) using per-fold mean and standard deviation computed jointly across both classes in the training set. This choice of baseline asks: "relative to a typical healthy control, which temporal features of this subject's actigraphy drive the prediction?" Because both classes are scaled in the same coordinate system, the sign of the deviation $(x_i - x_i')$ is directly interpretable: positive values indicate activity exceeding the healthy reference at that minute, and negative values indicate activity below it.

The IG attribution at each time point $i$ can be expressed as the product of two interpretable quantities: (A) the path-integrated gradient, representing the model's learned sensitivity at that time point, and (B) the deviation of the subject's input from the NC baseline. Displaying these two factors alongside the resulting IG attribution disentangles model sensitivity from input-space differences and clarifies the mechanism driving each attribution.

### 2.4.3 Occlusion Analysis

We performed an occlusion analysis (20) as a model-agnostic perturbation test, complementary to the gradient-based IG attributions. For each subject and each of the 24 one-hour windows, we replaced activity values within that window across all six days with the scaled equivalent of zero raw activity (using the fold’s StandardScaler), and predicted the MCI probability using the model on the perturbed input. The prediction shift is defined as $\Delta = p_{original} - p_{occluded,h}$ where $p_{original}$ is the model’s predicted probability of MCI on the unperturbed input and $p_{occluded,h}$ is the same probability after occluding hour $h$. $\Delta$ measures each hour's contribution; $\Delta > 0$ shows that the occluded window provides information supportive of an MCI classification, since its removal lowers the predicted probability; $\Delta < 0$ indicates that the window supports an NC classification. This polarity convention matches that of the IG attributions, where positive values likewise denote evidence towards MCI, allowing a qualitative comparison across the circadian cycle. Occlusion importance profiles were averaged across subjects in each class.

We converted all temporal outputs, including pooled attention, Integrated Gradients, gradients, deviations, and occlusion importance, into a 24-hour circadian format by folding the time series across days and averaging values minute-by-minute over the recording period. This process yielded a single mean daily profile for each signal, enabling consistent comparison of temporal importance patterns across subjects and methods.

# 3. Results and Discussion

## 3.1 Two Pareto-optimal network configurations isolate the effect of encoder adaptation

At the conclusion of the configuration search, twenty-one [21] configurations were retained based on three filtering criteria (median recall $\geq 0.60$, median specificity $\geq 0.70$, and the lower bound of the 95% CI for recall $\geq 0.50$). For these configurations, we conducted a Pareto front analysis (35) in the recall-specificity space, yielding two Pareto-optimal configurations. These models represent the optimal trade-off between recall and specificity within the explored configuration space. Both configurations share the same architecture and optimization settings: they use the AdamW optimizer (36) (learning rate $2 \times 10^{-4}$, weight decay $10^{-3}$), cosine learning rate decay(37), StandardScaler z-score normalization, and balanced class weighting. However, they differ in the extent to which the pretrained encoder is adapted during fine-tuning.

Figure 1 illustrates the architecture underlying both configurations: the pretrained PAT encoder maps the raw actigraphy signal to a sequence of 960 patch embeddings, which are aggregated via the learned attention pooling mechanism into a single fixed-length representation, passed through the classification head, and converted to a predicted MCI probability via a sigmoid output. The attention weights produced by the pooling layer are extracted for downstream interpretability analyses as described in Section 2.4.1.

In the Head-Only (HO) configuration, the encoder’s weights remain fully frozen during training to prevent catastrophic forgetting, and only the classification head is trained. In contrast, the ULMFiT(18) configuration proceeds in two phases: first, the classification head is trained for 10 epochs with the encoder frozen, allowing the task-specific layers to stabilize. Subsequently, the encoder's final layer is unfrozen and trained jointly with the head until no further improvement is observed on the validation AUC.

The two Pareto-optimal models exhibit comparable classification performance (Table 1), and neither configuration outperforms the other across all validation-set median metrics. The HO model achieves the higher median AUC (0.730 vs. 0.695) and specificity (0.850 vs. 0.800). The ULMFiT model achieves the higher Matthews Correlation Coefficient (MCC; 0.489 vs. 0.463), recall (0.700 vs. 0.600) and balanced accuracy (0.750 vs. 0.725). The 95% confidence intervals overlap for every metric, so the data do not separate the two configurations.

We designated ULMFiT as the primary model for subsequent analyses because it achieves higher MCC, recall, and balanced accuracy at the default threshold of 0.5, and because MCC and balanced accuracy account for the cohort's class imbalance (98 NC, 52 MCI). In addition, its lower limits of the 95% confidence interval for MCC (0.309 vs. 0), specificity (0.737 vs. 0.5) and balanced accuracy (0.65 vs. 0.5) are much higher than those of HO. HO is retained as the frozen-encoder comparator, and its results are presented in the Supplementary Material and referenced where the contrast is informative. The main interpretability findings, including the four-period attribution structure, hold for both configurations and therefore do not depend on this choice.

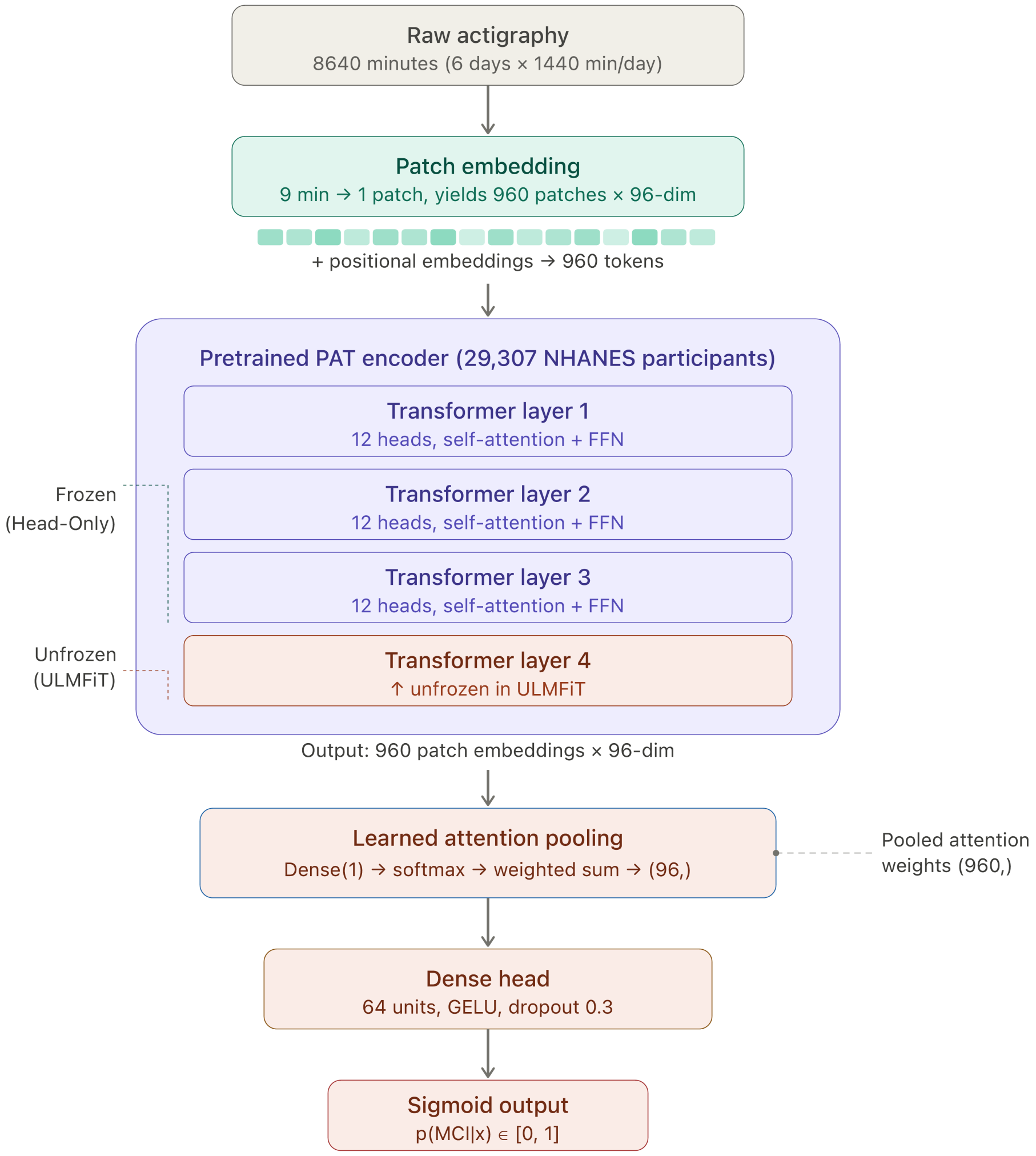

***Figure 1. Model architecture for the Head-Only (HO) and ULMFiT strategies.*** *A pretrained transformer encodes actigraphy into 960 × 96-dimensional patch embeddings; layers 1–3 remain frozen, while the final layer is unfrozen only in ULMFiT. Boxes shown in beige (Learned Attention pooling layer and dense head) denote components trained in both strategies using the ALBION dataset; Transformer layer 4 is trained only in ULMFiT and remains frozen in Head-Only. Embeddings are aggregated via attention pooling (Dense(1) + softmax) into a weighted representation passed to a classification head for MCI prediction. Dashed connections indicate where attention weights are extracted for interpretability.*

| Model | MCC | AUC | Recall | Specificity | Bal. Acc. |
| --- | --- | --- | --- | --- | --- |
| Head-Only | 0.463<br>[0, 0.562] | 0.730<br>[0.595, 0.85] | 0.600<br>[0.5, 0.636] | 0.850<br>[0.5, 0.947] | 0.725<br>[0.5, 0.766] |
| ULMFiT | 0.489<br>[0.309, 0.536] | 0.695<br>[0.585, 0.871] | 0.700<br>[0.5, 0.818] | 0.800<br>[0.737, 0.800] | 0.750<br>[0.65, 0.778] |

***Table 1. Classification performance of Pareto-optimal models.*** *Performance metrics are reported as medians across the five validation folds obtained via stratified 5-fold cross-validation. For each fold, metrics were computed on the held-out validation data. Confidence intervals (95% CI) were estimated using bootstrap resampling of the fold-wise metric values (10,000 iterations with replacement). Reported metrics include Matthews Correlation Coefficient (MCC), Area Under the ROC Curve (AUC), Recall (Sensitivity), Specificity, and Balanced Accuracy (Bal. Acc.).*

## 3.2 Model Comparison

As described in Section 2.3, model performance was compared against two baseline categories evaluated under the same 5-fold splits: end-to-end deep learning models trained on raw actigraphy (1D CNN, LSTM), and classical machine learning models [Logistic Regression (LR) and Light Gradient Boosting Machine (LightGBM)] using handcrafted circadian features, with and without participant age. Table 2 summarizes classification performance comparison across all evaluated models.

| Model | MCC | ROC-AUC | Recall | Specificity | Bal. Acc. |
| --- | --- | --- | --- | --- | --- |
| PAT ULMFiT | **0.489**<br>**[0.309,0.536]** | 0.695<br>[0.585,0.871] | 0.700<br>[0.500,0.818] | 0.800<br>[0.737,0.800] | **0.750**<br>**[0.650,0.778]** |
| PAT Head-Only | 0.463<br>[0.000,0.562] | 0.730<br>[0.595,0.850] | 0.600<br>[0.500,0.636] | **0.850**<br>**[0.500,0.947]** | 0.725<br>[0.500,0.766] |
| 1D CNN | 0.000<br>[0.000,0.489] | 0.670<br>[0.530,0.765] | 0.400<br>[0.000,1.000] | 0.850<br>[0.000,1.000] | 0.500<br>[0.500,0.739] |
| LSTM | 0.144<br>[0.035,0.354] | 0.590<br>[0.45,0.682] | **0.818**<br>**[0.700,1.000]** | 0.263<br>[0.211,0.450] | 0.575<br>[0.514,0.650] |
| LR<br>(no Age) | 0.323<br>[0.000,0.400] | 0.640<br>[0.530,0.705] | 0.546<br>[0.455,0.800] | 0.579<br>[0.400,0.842] | 0.648<br>[0.450,0.700] |
| LightGBM<br>(no Age) | 0.342<br>[0.189,0.426] | 0.713<br>[0.650,0.785] | 0.600<br>[0.546,0.700] | 0.700<br>[0.600,0.790] | 0.668<br>[0.600,0.713] |
| LR + Age | 0.289<br>[0.196,0.707] | 0.740<br>[0.699,0.860] | 0.700<br>[0.455,1.000] | 0.737<br>[0.500,0.750] | 0.650<br>[0.596,0.875] |
| LightGBM + Age | 0.433<br>[0.312,0.523] | **0.780**<br>**[0.751,0.857]** | 0.700<br>[0.455,0.800] | 0.750<br>[0.684,0.895] | 0.725<br>[0.660,0.775] |

***Table 2. Classification performance of PAT fine-tuned, deep-learning, and feature-engineered baselines for NC versus MCI classification.*** *Values are reported as median performance with 95% bootstrap confidence intervals across participant-level 5-fold cross-validation on the ALBION dataset comprising 150 Greek participants (98 NC, 52 MCI). PAT ULMFiT and PAT Head-Only use the pretrained actigraphy transformer (PAT-Large) with learned*

*attention pooling and differ only in encoder adaptation strategy, with ULMFiT partially fine-tuning the final encoder layer and Head-Only keeping the encoder fully frozen. The 1D CNN and LSTM models are end-to-end deep-learning baselines trained directly on the raw 8,640-minute actigraphy sequence. LR (no Age) and LightGBM (no Age) use 17 handcrafted actigraphy features derived from multi-cosinor analysis (harmonics 1–4) and non-parametric circadian metrics (IS, IV, L5, M10, RA). LR + Age and LightGBM + Age augment the same feature set with participant age. Logistic regression models employed MRMR feature selection prior to fitting (5 selected features without age, 10 with age). Classical machine-learning configurations correspond to the best-performing models identified in a previous nested cross-validation study (Section 2.3). All methods were evaluated using identical participant-level cross-validation splits.*

Among actigraphy-only models, the two PAT configurations achieved the strongest overall performance profile. PAT ULMFiT had the highest median MCC (0.489) and balanced accuracy (0.750) of all evaluated models, while PAT Head-Only achieved the highest median specificity (0.850). Both configurations outperformed the end-to-end deep learning baselines across most metrics, indicating that representations learned through large-scale actigraphy pretraining offer an advantage over training deep models from scratch on a cohort of this size.

Among classical ML models using actigraphy alone, LightGBM performed best (ROC-AUC 0.713, MCC 0.342). However, it trailed both PAT configurations on MCC and balanced accuracy, suggesting that handcrafted circadian features capture clinically relevant but incomplete information relative to the raw signal.

Adding participant age as a feature improved both ML classifiers in terms of ROC-AUC: LightGBM + Age achieved the highest ROC-AUC overall (0.780), exceeding both PAT configurations, and an MCC of 0.433, approaching PAT ULMFiT. Because age was not provided to either PAT model, these age-augmented baselines are best interpreted as reference rather than matched comparisons; notably, PAT ULMFiT still achieved the highest MCC and balanced accuracy using actigraphy alone.

Overall, fine-tuning a pretrained actigraphy transformer produced the strongest actigraphy-only performance, outperforming both deep learning models trained from scratch and handcrafted-feature pipelines. While LightGBM + Age's ROC-AUC underscores the value of demographic covariates, PAT ULMFiT's broader metric profile supports it as the most balanced model under the class imbalance present in this cohort (98 NC, 52 MCI).

## 3.3 Learned attention pooling concentrates on behavioral state transitions and is largely class-agnostic

As illustrated in Figure 2, ULMFiT produces a characteristic circadian pooled attention profile with a dominant peak at the sleep–wake transition (~06:00–07:00), where pooling weights reach a global maximum and coincide with the rising limb of the mean actigraphy curve. Additional peaks occur during the morning active period and the evening wind-down, while a pronounced trough appears in the mid-afternoon (~14:00–18:00), marking the lowest attention weighting across the 24-hour cycle. This concentration is also evident in the distribution of the most strongly attended (top 5%) patches per subject, which cluster predominantly in the early-morning and evening windows for both models (Supplementary Fig. S5).

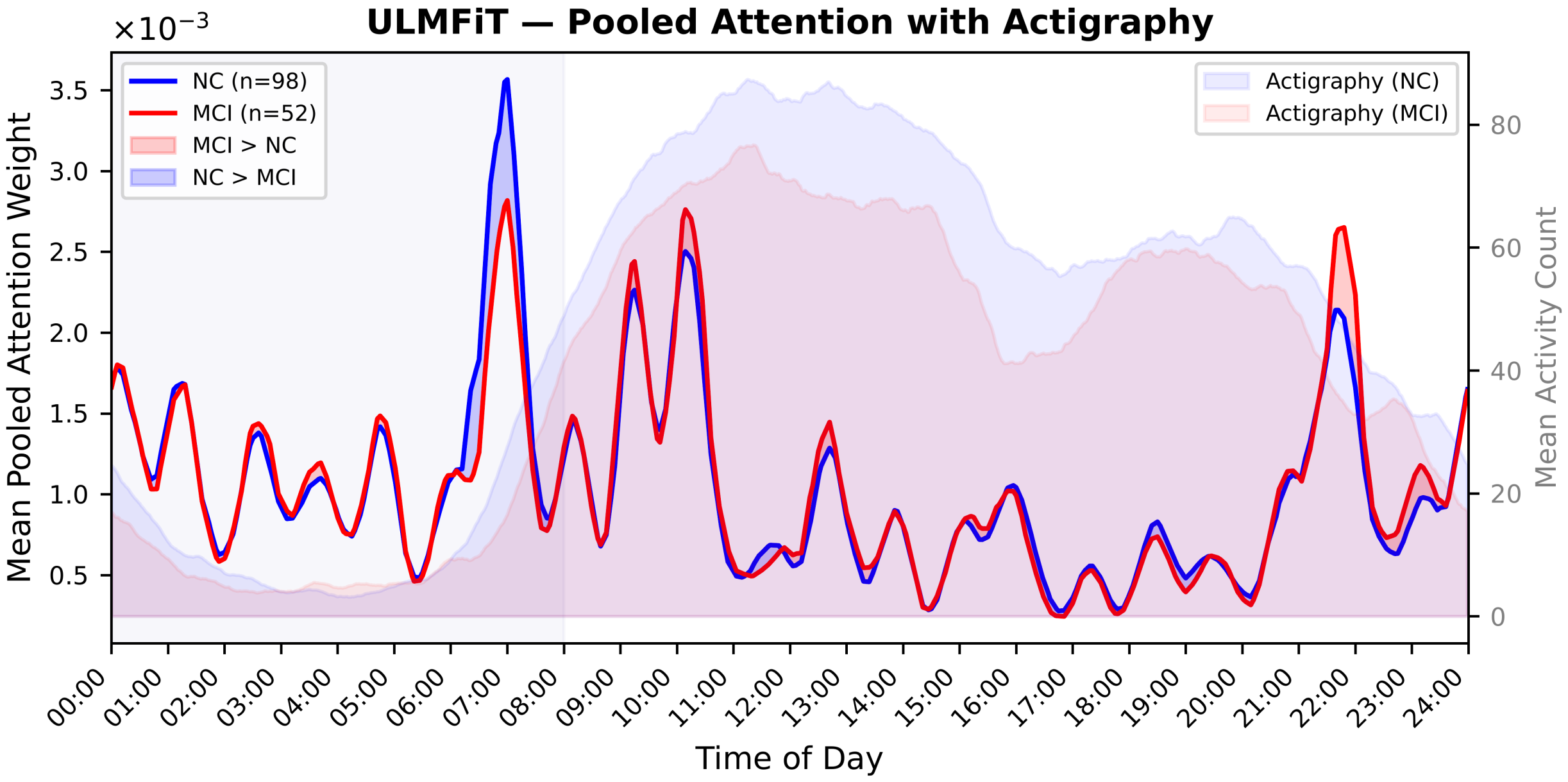

***Figure 2. Pooled attention overlaid with actigraphy profiles (ULMFiT model).*** *Circadian pooled attention profiles for NC (blue, n=98) and MCI (red, n=52) are shown together with mean actigraphy signals (transparent shaded areas, right axis) across the 24-hour cycle. Pooled attention weights (left axis) are obtained from the learned attention pooling layer of the ULMFiT model and averaged across subjects and days, with temporal smoothing (30-minute rolling average); Actigraphy traces show the corresponding mean activity counts for each class. The pooled attention profiles exhibit pronounced temporal modulation, with increased weighting observed during early morning hours (approximately 06:00–08:00, 09:00-11:00) and again during late evening periods (approximately 21:00–23:00). These intervals correspond to typical sleep–wake transition and sleep onset windows, respectively.*

The NC and MCI pooled attention curves nearly overlap across the circadian cycle, with class differences on the order of $10^{-4}$, an order of magnitude smaller than the peak pooling weights (Figure 2). This indicates that the pooling layer learns when to focus attention, i.e., primarily at transitions between behavioral states, but not how to weigh the two classes differentially. Consequently, the diagnostic signal distinguishing NC from MCI appears to lie in the representations within these windows, rather than in differences in attention allocation over time.

This class-agnostic pooling pattern does not result solely from fine-tuning. HO produces qualitatively similar profiles, though with less prominent peaks at late evening hours (Supplementary Fig. S1a–b, Fig. S2). The 2×2 heatmap in Figure 3 demonstrates that the same temporal structure appears across both models and classes. This consistency suggests that the focus of attention around behavioral transitions is inherited from the pretrained encoder representations. However, ULMFiT further enhances this pattern, as encoder adaptation increases normalized attention weights during peak periods.

The peak in attention weights at transitions between behavioral states suggests that the model relies more on these transitions than on absolute activity at individual time points. This aligns with clinical evidence indicating that disruptions in sleep–wake rhythm boundaries, such as blunted transitions and fragmented onsets or offsets, are among the earliest detectable markers of preclinical cognitive decline (38,39).

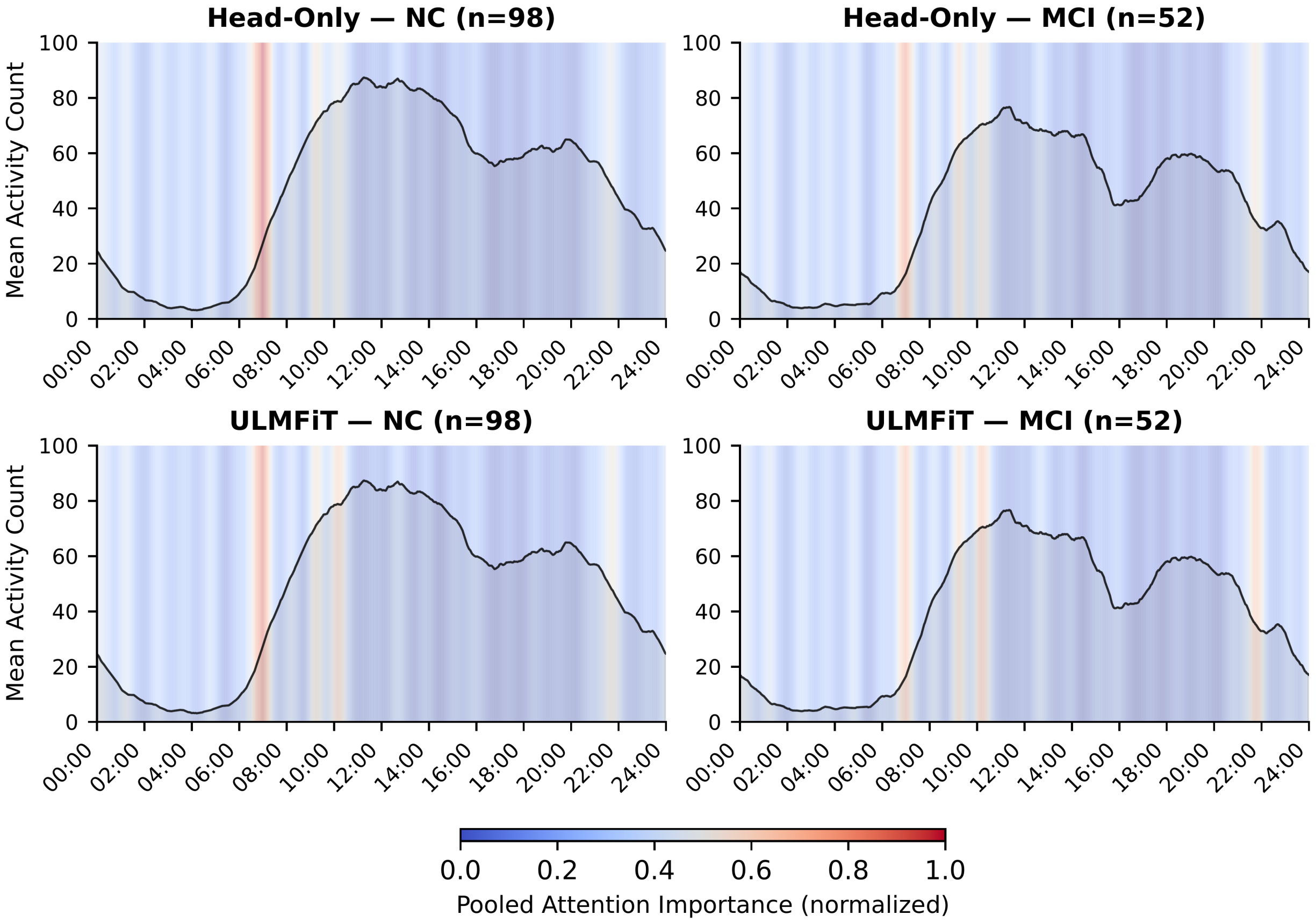

***Figure 3. Circadian pooled attention heatmaps across models and classes.*** *A 2×2 grid is shown for the HO and ULMFiT models (rows) and NC and MCI sample groups (columns). Color intensity represents pooled attention importance, normalized globally across all panels using min–max scaling over all subjects and models, enabling direct comparison of relative magnitudes between classes and training strategies. Mean actigraphy profiles are also shown (black line) for reference. Elevated pooled attention is observed during the early morning and late evening, particularly around sleep–wake transitions, as inferred from the mean actigraphy. Differences between NC and MCI appear as shifts in the relative intensity and distribution of high-attention regions across the circadian cycle.*

Pooled attention volatility did not differ between classes for either model (Mann-Whitney $p = 0.41$ and $p = 0.34$), supporting the validity of the circadian aggregation approach (Supplementary Fig. S3).

## 3.4 Model encodes a circadian sensitivity profile that switches polarity between night and day

Integrated Gradients (IG) were computed relative to a fold-specific NC-only baseline, representing the mean actigraphy of NC training subjects within each cross-validation fold as discussed in Section 2.4.2. In Figure 4, the components of IG are first shown using two cohort-averaged panels: the path-integrated gradient (Panel A), and the mean deviation of each class from the NC baseline in input space (Panel B). IGs are presented in Panel C.

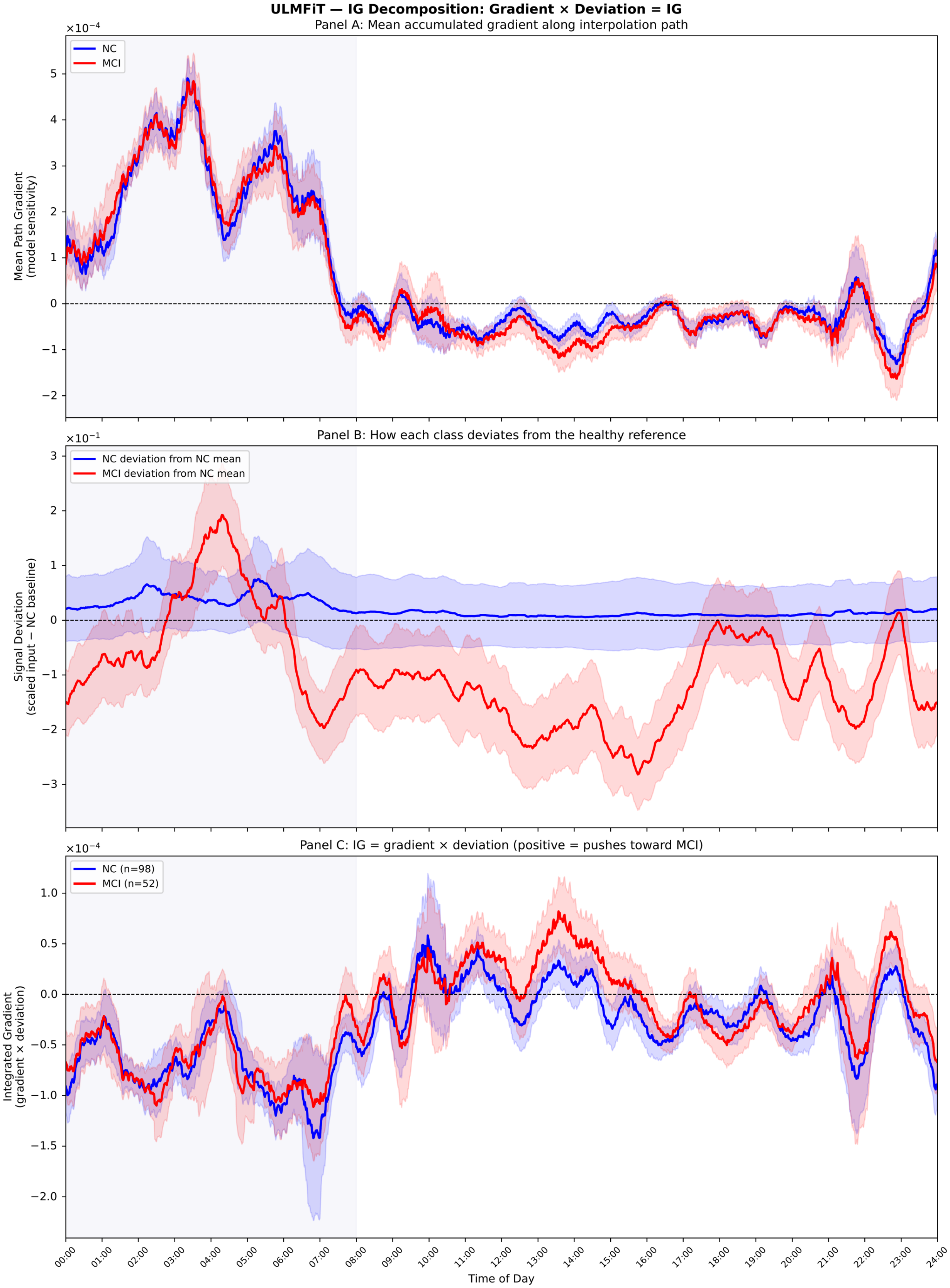

ULMFiT — IG Decomposition: Gradient × Deviation = IG
Panel A: Mean accumulated gradient along interpolation path
$\times 10^{-4}$
NC
MCI
Mean Path Gradient
(model sensitivity)
5
4
3
2
1
0
−1
−2
Panel B: How each class deviates from the healthy reference
$\times 10^{-1}$
NC deviation from NC mean
MCI deviation from NC mean
Signal Deviation
(scaled input − NC baseline)
3
2
1
0
−1
−2
−3
Panel C: IG = gradient × deviation (positive = pushes toward MCI)
$\times 10^{-4}$
NC (n=98)
MCI (n=52)
Integrated Gradient
(gradient × deviation)
1.0
0.5
0.0
−0.5
−1.0
−1.5
−2.0
00:00 01:00 02:00 03:00 04:00 05:00 06:00 07:00 08:00 09:00 10:00 11:00 12:00 13:00 14:00 15:00 16:00 17:00 18:00 19:00 20:00 21:00 22:00 23:00 24:00
Time of Day

***Figure 4. Integrated Gradients (IG) decomposition across the circadian cycle (ULMFiT model).*** *IG attributions are computed relative to a fold-specific NC-only baseline (mean healthy actigraphy) and decomposed into three components:* ***(A)*** *the path-averaged gradient, i.e., model sensitivity along the interpolation path;* ***(B)*** *the deviation from the NC baseline (scaled input minus baseline); and* ***(C)*** *the resulting Integrated Gradients giving the signed contribution of each time point to the prediction. Positive (negative) IG values indicate contributions toward the MCI (NC) class. Curves show the mean circadian profile across subjects for each class (NC: blue, n=98; MCI: red, n=52), averaged over days and smoothed with a circular moving average; shaded bands denote ±1 SEM across subjects. The shaded grey background marks the nocturnal period (00:00–08:00).*

Panel A reveals a polarity-switching sensitivity landscape that encodes the model's learned representation of normal versus MCI-associated activity timing. The path-averaged gradient is strongly positive throughout the nocturnal period, indicating that a local increase in activity during these hours raises the predicted probability of MCI. This reflects a representation the model has learned from the data: healthy subjects are largely quiescent at night, and any deviation toward nocturnal activity is treated as an MCI-associated signal. The gradient does not merely flag the presence of nocturnal activity; it amplifies it: the higher the gradient at a given time point, the more strongly any deviation from the NC baseline in that window will be magnified in the final attribution. Essentially, the nocturnal gradient functions as a high-gain amplifier for activity that violates the expected rest pattern of a healthy circadian profile.

The gradient is not consistently positive over the 24-hour cycle. It decreases during the morning and crosses zero at the sleep–wake boundary, then becomes weakly negative and stays so during the day. This reversal in polarity shows that the model's sensitivity has changed: a local drop in activity now raises the predicted likelihood of MCI (since negative times negative yields a positive). Consequently, the model has learned that daytime hypoactivity is also a sign of the MCI class. Healthy individuals sustain activity levels during waking hours, and those with activity below the healthy baseline are pushed toward the MCI class through the combined effect of negative deviations and negative gradients.

The combined effect of high positive gain at night and weak negative gain during the day forms what we term a circadian sensitivity profile. The polarity change at the sleep–wake boundary means that due to the model’s sensitivity sign switch, a person more active than healthy controls at night and less active during the day receives attribution contributions from both regimes that lean toward MCI. Importantly, this sensitivity profile is consistent across both NC and MCI subjects, as shown by the nearly overlapping gradient curves in Panel A. The main difference between the two classes in the final attribution is the variation from the NC baseline at each time point. When combined with the shared sensitivity landscape, this leads to the distinct integrated gradient profiles seen in Panel C.

The interaction between the circadian sensitivity landscape and the class-specific deviation profiles yields four temporally distinct attribution periods, each with a distinct mechanistic character.

**Period 1 — Early nocturnal (~00:00–03:30)**: The gradient is positive and rising towards its maximum positive values, yet the integrated gradient is strongly negative for both classes, with MCI more so. This apparent paradox is resolved by Panel B: at these hours, MCI subjects are hypoactive relative to the NC baseline, not hyperactive. The model is maximally sensitive to activity increases during a window in which it treats such increases as MCI-associated, but MCI subjects produce less activity on average than the healthy reference at precisely this moment. The product of a large positive gradient and a negative deviation yields a strongly negative attribution, pushing the prediction toward NC. The model's highest-sensitivity window and the direction of MCI deviation are therefore misaligned, actively counteracting MCI classification during early night.

**Period 2 - The nocturnal fragmentation window (~03:30–06:00)** shows a different dynamic. MCI deviations cross above zero and rise clearly during this period, peaking at ~04:00, consistent with increased nocturnal activity relative to the healthy reference, a pattern associated with fragmented sleep. This is the window in which one might expect the model to produce its strongest positive MCI attribution, given that both the deviation and gradient signs now align. However, by ~04:00, the gradient has decayed substantially from its earlier nocturnal peak, and the resulting attribution only approaches zero without clearly turning positive. Peak model sensitivity and peak MCI fragmentation are temporally misaligned; the gradient is steepest earlier in the night (~02:00–03:30) when MCI subjects are still hypoactive, and by the time MCI fragmentation emerges (~03:30–04:30), the gain has already diminished. The model, therefore, partially discounts a clinically recognized marker of MCI, not because it lacks sensitivity in principle, but because its sensitivity is concentrated in the slightly different temporal window relative to where the MCI signal actually appears.

**Period 3 - The sleep–wake transition and daytime (~06:00–17:00)** produce a qualitatively different attribution regime. As the gradient crosses zero at approximately 07:00–08:00 and becomes weakly negative, the sign logic reverses: MCI subjects show sustained negative deviations throughout the day, reflecting reduced daytime activity relative to the healthy reference, and the combination of negative gradient and negative deviation yields a persistent positive push toward MCI classification. The individual instantaneous magnitudes are modest relative to the nocturnal gradient peak, but this positive attribution is sustained for approximately 9 hours. The cumulative contribution of this sustained low-amplitude signal may rival or exceed the sharper nocturnal features and represents a qualitatively distinct classification mechanism, driven by the consistency of daytime hypoactivity across the full waking period rather than by any single salient event.

**Period 4 — The evening period (~17:00–24:00)** completes the circadian cycle and yields the clearest class separation visible in Panel C. A positive IG excursion emerges at approximately 22:00–23:00, with MCI attribution clearly exceeding NC, before declining after ~23:00 as the nocturnal positive gradient begins to reassert itself toward midnight. This evening window represents the most visually unambiguous MCI signal in the attribution profile, a point at which deviation direction, gradient sign, and class separation all align to produce a clear and interpretable push toward MCI classification. The subsequent decline as the nocturnal regime reasserts after ~23:00 closes the 24-hour cycle and returns the attribution structure to the conditions that characterized the early nocturnal Period 1 (~00:00–03:30), completing the circadian sensitivity loop.

The HO model displays the same four-period temporal structure identified in the ULMFiT analysis, reinforcing the idea that this circadian attribution pattern is an inherent property of the pretrained encoder representations, rather than a result of the fine-tuning strategy. However, the two models differ in how efficiently they encode this structure. Panel A of the HO decomposition shows that the gradient magnitudes are approximately twice as large as those of ULMFiT, accompanied by wider confidence bands across subjects (see Supplementary Fig. S6). This suggests that the frozen encoder requires greater raw sensitivity to achieve comparable class separation. In contrast, ULMFiT achieves a similar attribution structure with lower gradient amplitudes and tighter confidence bands. This indicates that partial adaptation of the encoder in the ULMFiT model yields more efficient internal representations, where the relevant circadian features are consistently encoded across the cohort.

The observed temporal misalignment during nighttime may reflect aspects of normal sleep architecture rather than a purely model-internal phenomenon. Slow-wave sleep is concentrated in the first part of the night, when sleep is typically most consolidated and spontaneous awakenings are least frequent, while sleep progressively lightens and nocturnal awakenings grow more frequent toward morning(40). Within this framework, the model's early-night sensitivity peak may therefore arise because early-night quiescence is the most stereotyped and reliable feature of a healthy circadian profile, rendering any deviation there maximally informative for MCI classification. Crucially, wrist actigraphy records gross motor activity rather than sleep stage: the electrophysiological disruption of deep slow-wave sleep most closely implicated in early Alzheimer's pathology (41–43) is therefore largely invisible to it, whereas the movement generated by arousals and rest–activity transitions, which surfaces predominantly in the lighter, later portion of the night, is what the device captures, and fragmentation quantified this way is a validated predictor of incident cognitive decline (44). The phase lag we observe in Figure 4 may thus reflect a dissociation between the window in which sleep disruption is most consequential and the later window in which its actigraphy-detectable signature emerges. This account remains tentative: actigraphy does not resolve sleep stages, and the mapping between clock time and sleep architecture varies across individuals, so polysomnographic validation would be required to confirm it.

## 3.5 The pooled attention layer preferentially weights time windows that carry the strongest attribution signal

Having characterized the circadian sensitivity profile through the IG decomposition, we ask whether the learned attention pooling layer, which aggregates patch representations before the classifier, independently selects the same time windows that exhibit the highest attribution magnitude.

| Condition | Pearson | Spearman | Smoothed Pearson | Smoothed Spearman |
| --- | --- | --- | --- | --- |
| ULMFiT NC | 0.621 | 0.580 | 0.914 | 0.884 |
| ULMFiT MCI | 0.550 | 0.515 | 0.854 | 0.805 |
| Head-Only NC | 0.573 | 0.547 | 0.895 | 0.860 |
| Head-Only MCI | 0.462 | 0.466 | 0.785 | 0.751 |

***Table 3. Correlation between pooled attention and Integrated Gradients (|IG|).*** *Pearson (linear) and Spearman (rank) correlations are reported between circadian pooled attention profiles and the absolute value of Integrated Gradients (|IG|), computed separately for each model (HO, ULMFiT) and class (NC, MCI) under two different preprocessing conditions. Correlations are computed directly on the circadian profiles both before smoothing and after smoothing using a 30-min moving average. The plots are shown in Supplementary Figure S4.*

Pooled attention and |IG| show moderate positive correlation at the raw circadian level (Pearson $r \approx 0.46–0.62$ across conditions), rising to strong correlation after applying a 30-minute moving average ($r \approx 0.79–0.91$; Table 3). The substantial increase from raw to smooth correlations indicates that alignment between the two quantities operates primarily at coarse circadian temporal scales; the pooling layer weights broad temporal windows rather than individual minutes, and IG attributions aggregate over similar scales.

Two systematic gradients are evident in the correlation structure. First, ULMFiT consistently shows a higher correlation than HO across all conditions, suggesting that partial encoder adaptation improves the pooling layer's calibration toward causally relevant time windows. Second, NC shows higher correlation than MCI in both models, indicating tighter alignment for the majority class, a pattern consistent with the model having more consistently encoded the healthy circadian profile during training. Together, these results qualify the pooling layer as an interpretable temporal aggregation mechanism: it performs genuine temporal selection, preferentially upweighting windows with high attribution magnitude, rather than averaging uniformly across the sequence.

Overall, the combination of lower gradient magnitudes with tighter confidence bands (Figure 4) and higher pooled attention–|IG| correlation in ULMFiT (Table 3) indicates a more internally coherent model overall. One in which the pooling layer is better calibrated to emphasize the time windows that genuinely drive classification, suggesting that partial encoder adaptation improves not only predictive efficiency but also the internal consistency of the model's interpretability structure.

## 3.6 Occlusion analysis independently confirms nocturnal dominance and corroborates the window that IG partially discounts

To validate the attribution patterns identified by IG in a model-agnostic way, we performed an occlusion model-agnostic test as described in Section 2.4.3. Occlusion importance over the circadian cycle is depicted in Figure 5.

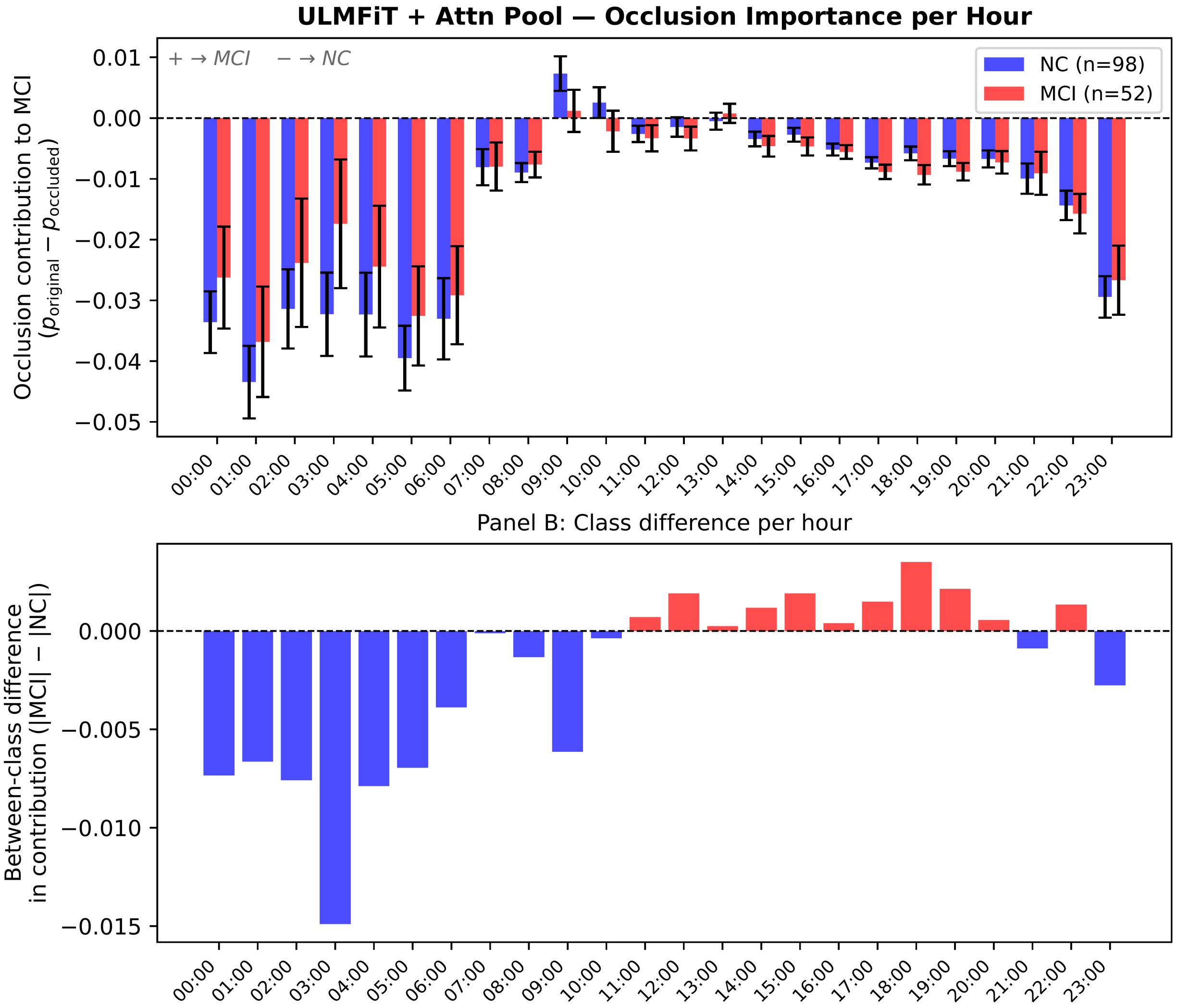

***Figure 5. Occlusion-based temporal importance across the circadian cycle (ULMFiT model).*** *Each 1-hour clock-time window was set to a quiescent (scaled-zero) state across all recording days, and the change in predicted probability* $\Delta = p_{original} - p_{occluded}$ *was measured. This quantity uses the same polarity as the Integrated Gradients attribution (Fig. 4C): positive values denote a window whose presence contributes toward an MCI classification (because occluding it lowers the predicted MCI probability* $p_{occluded}$*), and negative values denote a window that contributes toward NC (because occluding it raises the predicted MCI probability* $p_{occluded}$*). (A) Mean contribution per hour for NC (blue, n=98) and MCI (red, n=52); error bars denote the standard error of the mean (SEM). The nocturnal window (≈00:00–06:00) produces the largest-magnitude contributions in both groups, and these are negative — the natural nocturnal signal carries strong evidence toward NC — whereas mid-day windows contribute weakly. (B) Between-class difference in contribution (|MCI| − |NC|) per hour. Negative values identify windows whose NC-supporting contribution is larger for NC than for MCI subjects, i.e., windows on which the NC classification relies more heavily; the early-morning hours (≈00:00–06:00) are consistently negative, most strongly at 03:00, indicating that the model leans on this period to sustain the NC classification. Daytime differences are small and less consistent, in line with the limited per-hour daytime importance reported in the text.*

Occluding the nocturnal hours (00:00–06:00) produces the largest-magnitude prediction shifts of any temporal window, corroborating the high sensitivity of this period observed in Figure 4 Panel

A. These shifts are negative in both classes, indicating that removing information from the nocturnal signal increases the predicted probability of MCI. This suggests that the natural nocturnal activity pattern carries net evidence towards normal cognition, in agreement with the negative net attribution observed over the same period in Figure 4 Panel C. Note that occlusion replaces activity with zero whereas IG is computed relative to the NC mean, so the two methods use different reference points and their signs are not directly comparable.

The direction of this effect differs between classes in a manner consistent with the IG decomposition. NC predictions are more strongly destabilized than MCI predictions by nocturnal occlusion, suggesting that consolidated nighttime inactivity constitutes a more stable and heavily relied-upon feature of the NC representation. In contrast, MCI subjects, whose nocturnal activity is more variable and fragmented, appear less dependent on any single nocturnal hour for their classification.

In the class-difference plot of Figure 5 ($|MCI| - |NC|$), the 03:00–04:00 window exhibits the largest negative difference. Both classes show negative prediction shifts when this window is occluded, indicating that the natural signal within this period contributes evidence toward normal cognition. However, the shift is substantially larger in magnitude for NC subjects, meaning that removing information from this interval increases the predicted probability of MCI more strongly in the NC group than in the MCI group. This suggests that the 03:00–04:00 window contains features characteristic of preserved nocturnal organization on which the model relies for classification.

The comparison of occlusion with the IG analysis is informative. IG identified the 03:30-04:30 window as one where MCI fragmentation peaks but gradient magnitude has already decayed, attenuating the resulting attribution in Figure 4 (Panel C). Occlusion shows that the window is functionally important for the model’s predictions, but primarily through its contribution to the representation of normal nighttime structure. Together, the two methods provide complementary insight: IG analysis explains why the fragmentation signal is partially discounted through the phase-lag mechanism, while occlusion demonstrates that deviations from normal circadian organization at this time still influence the model’s behavior.

The evening period (22:00–24:00) also shows moderate, NC-supporting occlusion effects. Individual daytime hours, by contrast, show minimal occlusion impact; no single daytime hour is necessary for classification. This aligns with the low-amplitude but sustained daytime IG signal identified in Period 3: the model's daytime sensitivity is distributed across approximately nine hours rather than concentrated in any single window, and hourly occlusion resolution is too coarse to capture this cumulative contribution. The contrast between IG and occlusion in the daytime period therefore reflects a methodological difference rather than a substantive disagreement; IG integrates attribution across the full daytime window and reveals its cumulative significance, whereas hourly occlusion treats each hour as individually dispensable.

Finally, a comparison between models reveals that Head-Only exhibits larger per-hour occlusion effects than ULMFiT (up to $-0.075$ versus a maximum of $-0.044$; Supplementary Fig. S7), suggesting that the ULMFiT model distributes classification-relevant information more evenly across the recording. This is consistent with the lower gradient magnitudes and tighter confidence bands observed in the IG analysis, and reinforces the interpretation that partial encoder adaptation produces representations that are more robust to localized temporal perturbation, a property that may be advantageous in deployment settings where data quality varies across recording windows.

# 4. Conclusions

This study demonstrates that the Pretrained Actigraphy Transformer (PAT) can be successfully adapted for normal cognition (NC) versus Mild Cognitive Impairment (MCI) classification using six days of wrist actigraphy without manual feature engineering. Model selection identified two Pareto-optimal configurations, identical in downstream architecture but differing in encoder adaptation strategy: a Head-Only (HO) approach with a fully frozen encoder and a ULMFiT approach with partial encoder fine-tuning. This controlled comparison enabled the examination of the effect of encoder adaptation independently of architectural confounders, providing insight into how fine-tuning influences both predictive performance and learned representations. Beyond classification performance, the study combined attention-based, gradient-based, and perturbation-based interpretability analyses to characterize the temporal features underlying model decisions and to evaluate the extent to which attention pooling reflects meaningful temporal importance.

Across the two Pareto-optimal configurations, the fine-tuned models achieved a median AUC of approximately 0.70 and an MCC of approximately 0.49. Recall reached 0.60 for the Head-Only configuration and 0.70 for ULMFiT, while specificity ranged from 0.80 to 0.85. These results are broadly comparable to those of feature-engineered classical machine learning baselines that we developed and evaluated using repeated nested cross-validation on the same cohort, but were obtained directly from raw actigraphy without manual feature design. Although the cohort is modest in size and drawn from a single site, limiting strong claims about generalizability, the findings suggest that pretrained actigraphy representations contain information relevant to MCI detection and that fine-tuning PAT is a viable alternative to hand-crafted feature pipelines.

To our knowledge, this is the first reported application of a foundation model pretrained on large-scale general population actigraphy to the problem of MCI classification. As such, the present work provides an initial benchmark for evaluating future foundation-model approaches to detecting cognitive impairment from wearable sensor data.

Application of a three-panel Integrated Gradients (IG) decomposition, separating the path-averaged gradient, the deviation from the healthy reference, and their product, reveals a temporally structured sensitivity landscape that varies systematically across the circadian cycle. Specifically, the model exhibits strongly positive gradients during nocturnal hours, such that activity above the healthy reference at night is associated with a push toward MCI classification, and weakly negative gradients during daytime hours, such that hypoactivity relative to the healthy reference is similarly associated with a push toward MCI. The polarity switch between these two regimes occurs at the sleep–wake transition, suggesting that the model differentiates between nocturnal and daytime deviations from the healthy reference when forming its predictions. Critically, this structure is only recoverable through the three-panel decomposition: collapsing gradient and deviation into a single attribution map obscures the opposing sign contributions and would misrepresent the model's sensitivity at windows where the two terms partially cancel. These findings are indicative of the model's learned decision boundary and should be interpreted as characterizing model behavior rather than as direct evidence of the underlying physiological mechanisms.

The decomposition further identified a temporal dissociation between the model's peak nocturnal sensitivity, occurring approximately between 02:30 and 03:30, and the peak deviation of MCI subjects from the healthy baseline, which emerged later, approximately between 03:30 and 04:30. Because the path-averaged gradient had substantially decayed by the time this discriminative deviation reached its maximum, attribution at the clinically recognized nocturnal fragmentation window was correspondingly reduced. This phase-lag structure was only detectable through the gradient–deviation decomposition and would not have been apparent from a conventional single-panel attribution map. One possible interpretation is that this dissociation reflects aspects of normal sleep architecture, whereby slow-wave sleep is concentrated earlier in the night, and fragmentation-related movement patterns become more apparent during later sleep cycles. This interpretation is consistent with prior evidence from a WatchPAT-based sub-study of the ALBION cohort, which found that a lower percentage of deep sleep was associated with increased odds of MCI classification (22,45). However, the present findings primarily establish a temporal dissociation between model sensitivity and the emergence of discriminative actigraphy features. Because actigraphy does not resolve sleep stages, evaluation of the proposed biological interpretation would require validation against polysomnographic measurements, which were not available in the present cohort or the sub-cohort analyzed in the previous ALBION study (45).

Convergence across three complementary interpretability methods strengthens confidence in the identified temporal patterns. Learned attention pooling weights show a moderate positive correlation with IG attribution magnitude at the raw minute level (Pearson $r \approx 0.46–0.62$), rising substantially to approximately 0.79–0.91 after 30-minute moving averaging. This indicates that the alignment between the two measures operates primarily at coarse circadian temporal scales rather than at fine-grained within-hour resolution. This suggests that the learned attention pooling layer performs meaningful temporal selection, upweighting windows that also carry the strongest attribution signal, and is consistent with its interpretation as an interpretable temporal aggregation mechanism rather than a simple averaging operation. Independently, a model-agnostic occlusion analysis confirms the dominance of nocturnal windows for classification and further indicates that these windows serve primarily as evidence of intact NC circadian structure. Their removal disproportionately destabilizes NC predictions, a direction consistent with the net IG signal. While convergence across methods increases the plausibility of these interpretations, it does not constitute causal evidence; all three methods characterize model behavior with respect to the input and should not be taken as direct evidence of the physiological features driving MCI in this population.

A comparison of the two Pareto-optimal configurations suggests that partial encoder adaptation refines rather than fundamentally alters the model's learned temporal strategy. The ULMFiT configuration yields gradient magnitudes approximately half those of the Head-Only configuration, with noticeably tighter confidence bands. This indicates that the fine-tuned encoder achieves comparable or slightly improved class separation using representations that require less raw sensitivity to drive classification. Importantly, the four-period circadian structure identified through the IG decomposition, spanning early nocturnal hypoactivity, nocturnal fragmentation, daytime hypoactivity, and evening oscillations, was preserved across both configurations, suggesting that this temporal organization is already present in the pretrained representations rather than emerging solely through task-specific adaptation. These findings are consistent with the interpretation that the PAT encoder captures temporally meaningful structure that transfers to the MCI classification task, and that fine-tuning primarily improves the efficiency and internal coherence of those representations rather than redirecting the model toward qualitatively different temporal features.

Several limitations of the present study warrant explicit acknowledgment. The dataset comprises 150 subjects, with a class distribution of roughly 65% NC and 35% MCI, which limits overall statistical power, particularly for fine-grained analyses such as the per-hour occlusion experiments, where effect sizes are small, and confidence intervals are correspondingly wide. With five folds, the reported bootstrap intervals approximate the range of fold-level values and should be interpreted descriptively. In addition, hyperparameter selection and performance estimation were performed using the same cross-validation framework, and early stopping was based on the same validation folds used for reporting. Although all reported predictions and interpretability analyses were strictly out-of-sample at the subject level, configuration selection and performance evaluation were not fully decoupled, introducing the possibility of optimistic bias in the reported performance metrics. Consequently, the observed results should be interpreted as estimates within the current dataset rather than as measures of future generalization performance. Independent replication on an external dataset, ideally drawn from a different cohort, recording site, and actigraphy device, will be necessary to establish the robustness and generalizability of both the classification performance and the interpretability findings reported here.

Another limitation concerns the etiological heterogeneity of the MCI group itself. MCI in the ALBION cohort was defined clinically and likely includes individuals with prodromal Alzheimer’s disease, other neurodegenerative conditions, cerebrovascular contributions, or depression related cognitive impairment, each potentially associated with a distinct rest-activity phenotype. This heterogeneity makes the binary NC-MCI discrimination task more demanding than it would be for a homogeneous patient group. These considerations further reinforce the exploratory nature of the current findings and highlight the importance of replication in more comprehensively characterized cohorts.

A further limitation concerns the interpretation of nighttime activity. Wrist actigraphy measures movement and does not directly measure sleep; without a sleep-scoring algorithm or a sleep diary, quiet wakefulness cannot be separated from sleep, and no such methods were applied here. All analyses were performed in clock time; a nocturnal window was used as a proxy for the sleep period. Individual sleep timing varies and may differ between NC and MCI participants. References to sleep, nocturnal fragmentation or sleep architecture should therefore be read as referring to clock-time windows and not to individually defined sleep periods, and group differences in sleep timing could contribute to the attribution patterns.

Despite these limitations, the current results indicate that foundation models pretrained on large, general population actigraphy datasets could serve as a scalable method for detecting MCI from wearable data. This approach avoids the need for labor-intensive feature engineering or cohort-specific signal-processing pipelines. Given the strong performance of age-augmented models in this cohort, integrating wearable data with demographic and clinical information into multimodal foundation models is a promising future direction. As wearable datasets grow and actigraphy foundation models become more tailored to clinical populations, combining pretrained transformer fine-tuning with a multi-method interpretability framework—using learned attention pooling, IG decomposition, and model-agnostic occlusion—provides a principled way to understand the temporal features driving model decisions. Such multi-method interpretability is crucial for clinical translation, where transparency and alignment with established circadian patterns of cognitive impairment are as vital as predictive accuracy.

# Ethics statement

This study was approved by the Ethics Committee of the National and Kapodistrian University of Athens (approval number: 346/2026). All procedures were conducted in accordance with relevant national laws and institutional guidelines, as well as the principles of the Declaration of Helsinki. Written informed consent was obtained from all participants prior to their participation in the study.

# Funding

This work was supported by the Hellenic Foundation for Research and Innovation (H.F.R.I.) under the "Basic Research Financing (Horizontal support of all Sciences)" call, as part of the National Recovery and Resilience Plan "Greece 2.0," funded by the European Union – Next Generation EU [H.F.R.I. Project Number: 16472].

# References

1. Petersen RC. Mild Cognitive Impairment. Continuum. 2016 Apr 1;22(2):404–18. doi:10.1212/CON.0000000000000313
2. van Dyck CH, Swanson CJ, Aisen P, Bateman RJ, Chen C, Gee M, et al. Lecanemab in Early Alzheimer’s Disease. N Engl J Med. 2023 Jan 4;388(1):9–21. doi:10.1056/NEJMoa2212948
3. Sims JR, Zimmer JA, Evans CD, Lu M, Ardayfio P, Sparks J, et al. Donanemab in Early Symptomatic Alzheimer Disease: The TRAILBLAZER-ALZ 2 Randomized Clinical Trial. JAMA. 2023 Aug 8;330(6):512–27. doi:10.1001/jama.2023.13239 PubMed PMID: 37459141.
4. Knopman DS, Petersen RC. Mild Cognitive Impairment and Mild Dementia: A Clinical Perspective. Mayo Clin Proc. 2014 Oct 1;89(10):1452–9. doi:10.1016/j.mayocp.2014.06.019
5. Whelan R, Barbey FM, Cominetti MR, Gillan CM, Rosická AM. Developments in scalable strategies for detecting early markers of cognitive decline. Transl Psychiatry. 2022 Nov 9;12(1):473. doi:10.1038/s41398-022-02237-w
6. Piau A, Wild K, Mattek N, Kaye J. Current State of Digital Biomarker Technologies for Real-Life, Home-Based Monitoring of Cognitive Function for Mild Cognitive Impairment to Mild Alzheimer Disease and Implications for Clinical Care: Systematic Review. J Med Internet Res. 2019 Aug 30;21(8):e12785. doi:10.2196/12785
7. Sadeh A, Acebo C. The role of actigraphy in sleep medicine. Sleep Med Rev. 2002 Apr;6(2):113–24. doi:10.1053/smrv.2001.0182 PubMed PMID: 12531147.
8. Li P, Gao L, Gaba A, Yu L, Cui L, Fan W, et al. Circadian disturbances in Alzheimer’s disease progression: a prospective observational cohort study of community-based older adults. Lancet Healthy Longev. 2020 Dec 1;1(3):e96–105. doi:10.1016/S2666-7568(20)30015-5
9. Gao C, Haghayegh S, Zheng X, Cai R, Rutter MK, Bennett D, et al. Actigraphy-Assessed Daytime Napping Links to Mild Cognitive Impairment and Dementia in Middle-to-Older

Aged Adults. Sleep. 2024 May 1;47(Supplement_1):A97. doi:10.1093/sleep/zsae067.0225

10. Wang W, Wanigatunga AA, Etzkorn LH, Rabinowitz JA, Palta P, Pike JR, et al. Association Between Circadian Rest-Activity Rhythms and Incident Dementia in Older Adults. Neurology. 2026 Jan 27;106(2):e214513. doi:10.1212/WNL.0000000000214513
11. Li J, Rong Y, Meng H, Lu Z, Kwok T, Cheng H. TATC: Predicting Alzheimer’s Disease with Actigraphy Data. In. London United Kingdom: ACM; 2018 [cited 2026 May 5]. p. 509–18. Available from: https://dl.acm.org/doi/10.1145/3219819.3219831 doi:10.1145/3219819.3219831
12. Liu Z, Zhang L, Wu J, Zheng Z, Gao J, Lin Y, et al. Machine learning-based classification of circadian rhythm characteristics for mild cognitive impairment in the elderly. Front Public Health. 2022 Oct 28;10:1036886. doi:10.3389/fpubh.2022.1036886 PubMed PMID: 36388285; PubMed Central PMCID: PMC9650188.
13. Luo X, Yin Z, Sun X, Li K. Sleep quality modifies the association between nocturnal sleep, daytime napping, and mild cognitive impairment: A population-based dose-response study. Sleep Med X. 2026 Dec 1;11:100175. doi:10.1016/j.sleepx.2026.100175
14. Abbaspourazad S, Elachqar O, Miller AC, Emrani S, Nallasamy U, Shapiro I. Large-scale Training of Foundation Models for Wearable Biosignals [Internet]. arXiv; 2024 [cited 2026 Jun 4]. Available from: http://arxiv.org/abs/2312.05409 doi:10.48550/arXiv.2312.05409
15. Gu X, Shu Y, Han J, Liu Y, Liu Z, Anibal J, et al. Foundation Models for Biosignals: A Survey [Internet]. 2025 [cited 2026 Jun 4]. Available from: https://www.techrxiv.org/doi/full/10.36227/techrxiv.175606236.62808131/v1 doi:10.36227/techrxiv.175606236.62808131/v1
16. Bommasani R, Hudson DA, Adeli E, Altman R, Arora S, Arx S von, et al. On the Opportunities and Risks of Foundation Models [Internet]. arXiv; 2022 [cited 2026 Dec 8]. Available from: http://arxiv.org/abs/2108.07258 doi:10.48550/arXiv.2108.07258
17. Ruan FY, Zhang A, Oh JY, Jin S, Jacobson NC. A Foundation Model for Wearable Movement Data in Mental Health Research. IEEE J Biomed Health Inform. 2026;1–11. doi:10.1109/JBHI.2026.3694809
18. Howard J, Ruder S. Universal Language Model Fine-tuning for Text Classification. In: Gurevych I, Miyao Y, editors. Proceedings of the 56th Annual Meeting of the Association for Computational Linguistics (Volume 1: Long Papers) [Internet]. Melbourne, Australia: Association for Computational Linguistics; 2018 [cited 2026 Dec 8]. p. 328–39. Available from: https://aclanthology.org/P18-1031/ doi:10.18653/v1/P18-1031
19. Sundararajan M, Taly A, Yan Q. Axiomatic Attribution for Deep Networks [Internet]. arXiv; 2017 [cited 2026 May 5]. Available from: http://arxiv.org/abs/1703.01365 doi:10.48550/arXiv.1703.01365
20. Resta M, Monreale A, Bacciu D. Occlusion-Based Explanations in Deep Recurrent Models for Biomedical Signals. Entropy. 2021 Aug;23(8):1064. doi:10.3390/e23081064
21. Scarmeas N, Daskalaki A, Kalligerou F, Ntanasi E, Mamalaki E, Gargalionis AN, et al. Initial Data and a Clinical Diagnosis Transition for the Aiginition Longitudinal Biomarker Investigation of Neurodegeneration (ALBION) Study. Medicina (Mex). 2022 Aug 30;58(9):1179. doi:10.3390/medicina58091179 PubMed PMID: 36143858; PubMed Central PMCID: PMC9501022.

22. Tsapanou A, Margoni A, Pavlou E, Ntanasi E, Mamalaki E, Manolakos E, et al. Objective Sleep Measures and Cognition in Middle-Aged and Older Adults: A Cross-Sectional and Longitudinal Analysis in the ALBION Study. Med Sci. 2026 Jul;14(3):340. doi:10.3390/medsci14030340
23. Drouka A, Chatzispyrellis S, Brikou D, Ntanasi E, Mamalaki E, Chatzipanagiotou S, et al. Association between adherence to the Mediterranean-DASH Intervention for Neurodegenerative Delay (MIND) diet and cerebrospinal fluid Alzheimer’s disease biomarkers in middle-life individuals without dementia: the ALBION study. Nutr Neurosci. 2026 Jun;29(6):753–63. doi:10.1080/1028415X.2025.2599457 PubMed PMID: 41368801.
24. Petersen RC, Smith GE, Waring SC, Ivnik RJ, Tangalos EG, Kokmen E. Mild cognitive impairment: clinical characterization and outcome. Arch Neurol. 1999 Mar;56(3):303–8. doi:10.1001/archneur.56.3.303 PubMed PMID: 10190820.
25. Quinn BP. Diagnostic and Statistical Manual of Mental Disorders, Fourth Edition, Primary Care Version. Prim Care Companion J Clin Psychiatry. 1999 Apr;1(2):54–5. PubMed Central PMCID: PMC181059.
26. McKhann G, Drachman D, Folstein M, Katzman R, Price D, Stadlan EM. Clinical diagnosis of Alzheimer’s disease. Neurology. 1984 Jul;34(7):939–939. doi:10.1212/WNL.34.7.939
27. Philips Respironics | Actigraphy monitoring devices [Internet]. [cited 2026 Jun 4]. Available from: https://www.actigraphy.respironics.com/solutions/actigraphy.aspx
28. MotionWatch 8. CamNtech [Internet]. 2020 Feb 1 [cited 2026 Jun 4]. Available from: https://www.camntech.com/motionwatch-8/
29. Ilse M, Tomczak J, Welling M. Attention-based Deep Multiple Instance Learning. In: Proceedings of the 35th International Conference on Machine Learning [Internet]. PMLR; 2018 [cited 2026 Jul 23]. p. 2127–36. Available from: https://proceedings.mlr.press/v80/ilse18a.html
30. Hendrycks D, Gimpel K. Gaussian Error Linear Units (GELUs) [Internet]. 2016 [cited 2026 Jun 5]. Available from: https://arxiv.org/abs/1606.08415v5
31. Srivastava N, Hinton G, Krizhevsky A, Sutskever I, Salakhutdinov R. Dropout: A Simple Way to Prevent Neural Networks from Overfitting. J Mach Learn Res. 2014;15(56):1929–58.
32. Cornelissen G. Cosinor-based rhythmometry. Theor Biol Med Model. 2014 Apr 11;11:16. doi:10.1186/1742-4682-11-16 PubMed PMID: 24725531; PubMed Central PMCID: PMC3991883.
33. Van Someren EJ, Swaab DF, Colenda CC, Cohen W, McCall WV, Rosenquist PB. Bright light therapy: improved sensitivity to its effects on rest-activity rhythms in Alzheimer patients by application of nonparametric methods. Chronobiol Int. 1999 Jul;16(4):505–18. doi:10.3109/07420529908998724 PubMed PMID: 10442243.
34. Peng H, Long F, Ding C. Feature selection based on mutual information: criteria of max-dependency, max-relevance, and min-redundancy. IEEE Trans Pattern Anal Mach Intell. 2005 Aug;27(8):1226–38. doi:10.1109/TPAMI.2005.159 PubMed PMID: 16119262.
35. Sánchez MS, Ortiz MC, Sarabia LA, Lletí R. On Pareto-optimal fronts for deciding about sensitivity and specificity in class-modelling problems. Anal Chim Acta. 2005 Jul 15;Papers Presented at the 9th International Conference on Chemometrics in Analytical Chemistry544(1):236–45. doi:10.1016/j.aca.2004.12.084

36. Loshchilov I, Hutter F. Decoupled Weight Decay Regularization [Internet]. arXiv; 2019 [cited 2026 Dec 9]. Available from: http://arxiv.org/abs/1711.05101 doi:10.48550/arXiv.1711.05101
37. Loshchilov I, Hutter F. SGDR: Stochastic Gradient Descent with Warm Restarts [Internet]. arXiv; 2017 [cited 2026 Jul 24]. Available from: http://arxiv.org/abs/1608.03983 doi:10.48550/arXiv.1608.03983
38. Musiek ES, Bhimasani M, Zangrilli MA, Morris JC, Holtzman DM, Ju YES. Circadian Rest-Activity Pattern Changes in Aging and Preclinical Alzheimer Disease. JAMA Neurol. 2018 May 1;75(5):582–90. doi:10.1001/jamaneurol.2017.4719
39. Musiek ES, Holtzman DM. Mechanisms linking circadian clocks, sleep, and neurodegeneration. Science. 2016 Nov 25;354(6315):1004–8. doi:10.1126/science.aah4968
40. Ohayon MM, Carskadon MA, Guilleminault C, Vitiello MV. Meta-Analysis of Quantitative Sleep Parameters From Childhood to Old Age in Healthy Individuals: Developing Normative Sleep Values Across the Human Lifespan. Sleep. 2004 Oct 1;27(7):1255–73. doi:10.1093/sleep/27.7.1255
41. Ju YES, Ooms SJ, Sutphen C, Macauley SL, Zangrilli MA, Jerome G, et al. Slow wave sleep disruption increases cerebrospinal fluid amyloid-β levels. Brain. 2017 Aug 1;140(8):2104–11. doi:10.1093/brain/awx148
42. Lucey BP, McCullough A, Landsness EC, Toedebusch CD, McLeland JS, Zaza AM, et al. Reduced non-rapid eye movement sleep is associated with tau pathology in early Alzheimer’s disease. Sci Transl Med. 2019 Jan 9;11(474):eaau6550. doi:10.1126/scitranslmed.aau6550 PubMed PMID: 30626715; PubMed Central PMCID: PMC6342564.
43. Mander BA, Marks SM, Vogel JW, Rao V, Lu B, Saletin JM, et al. β-amyloid disrupts human NREM slow waves and related hippocampus-dependent memory consolidation. Nat Neurosci. 2015 Jul;18(7):1051–7. doi:10.1038/nn.4035
44. Lim ASP, Kowgier M, Yu L, Buchman AS, Bennett DA. Sleep Fragmentation and the Risk of Incident Alzheimer’s Disease and Cognitive Decline in Older Persons. Sleep. 2013 Jul 1;36(7):1027–32. doi:10.5665/sleep.2802 PubMed PMID: 23814339; PubMed Central PMCID: PMC3669060.
45. Foukarakis I, Sampatakakis SN, Mamalaki E, Kyrozis A, Ntanasi E, Tsapanou A, et al. Sleep architecture in Alzheimer’s disease continuum: The deep sleep question. Open Life Sci. 2025 Mar 25;20(1):20251077. doi:10.1515/biol-2025-1077 PubMed PMID: 40151623; PubMed Central PMCID: PMC11947663.

# Supplementary Material

## Contents

# Section S1 — Attention Pooling Analysis

The following figures characterize the behavior of the learned attention pooling layer across the circadian cycle. Unlike global average pooling, the attention pooling mechanism assigns a scalar weight to each temporal patch, which is then used to form a weighted sum of patch embeddings passed to the classification head. These weights, referred to here as pooled attention, can therefore be interpreted as a measure of the relative importance the model assigns to each time window when forming its classification decision, though not as a direct measure of causal importance.

Figures S1–S2 characterize the temporal structure and magnitude of these weights across the 24-hour cycle for both the Head-Only (HO) and ULMFiT fine-tuning strategies, and examine their relationship to the underlying actigraphy signal. Figure S3 quantifies day-to-day variability in attention weights at the subject level, Figure S4 shows the correlation between pooled attention and Integrated Gradients magnitude, and Figure S5 identifies which hours of the day concentrate the highest-weighted patches.

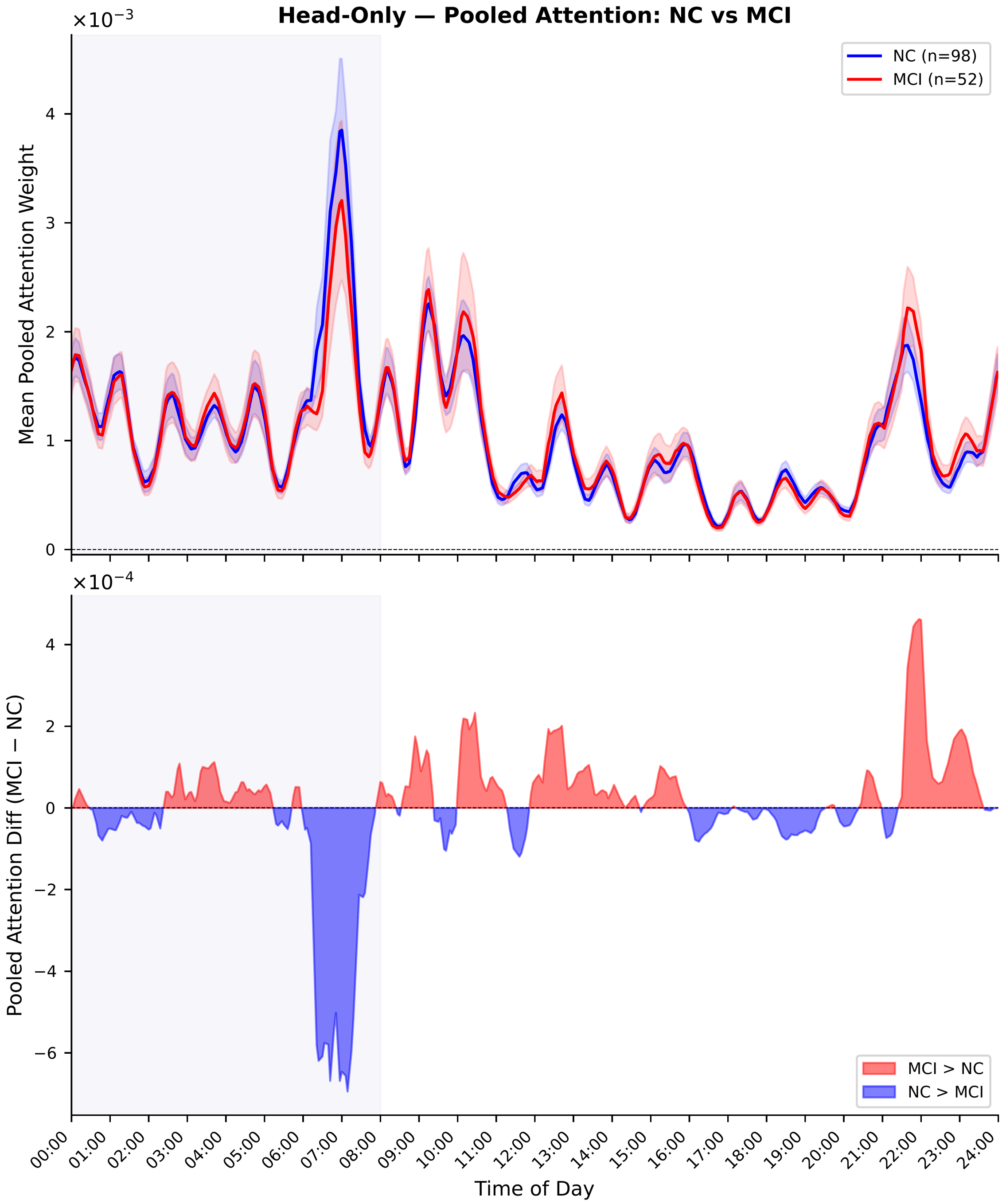

***Figure S1a. Circadian pooled attention profile for the Head-Only (HO) model*** *(a) Mean pooled attention weights across the 24-hour cycle for NC (blue, n=98) and MCI (red, n=52), obtained from patch-level attention weights averaged per subject across six recording days to yield individual circadian profiles, then averaged across subjects and applying temporal smoothing (30-minute rolling average). Shaded regions represent the standard error of the mean (SEM) across subjects. The shaded background indicates the approximate night period (00:00–08:00). (b) Difference between class-averaged pooled attention profiles (MCI − NC), where positive values (red) indicate higher contribution of that time window to the classification vector in MCI, and negative values (blue) indicate higher contribution in NC. Overall, the model shows increased weighting in the early morning and late evening hours for both classes.*

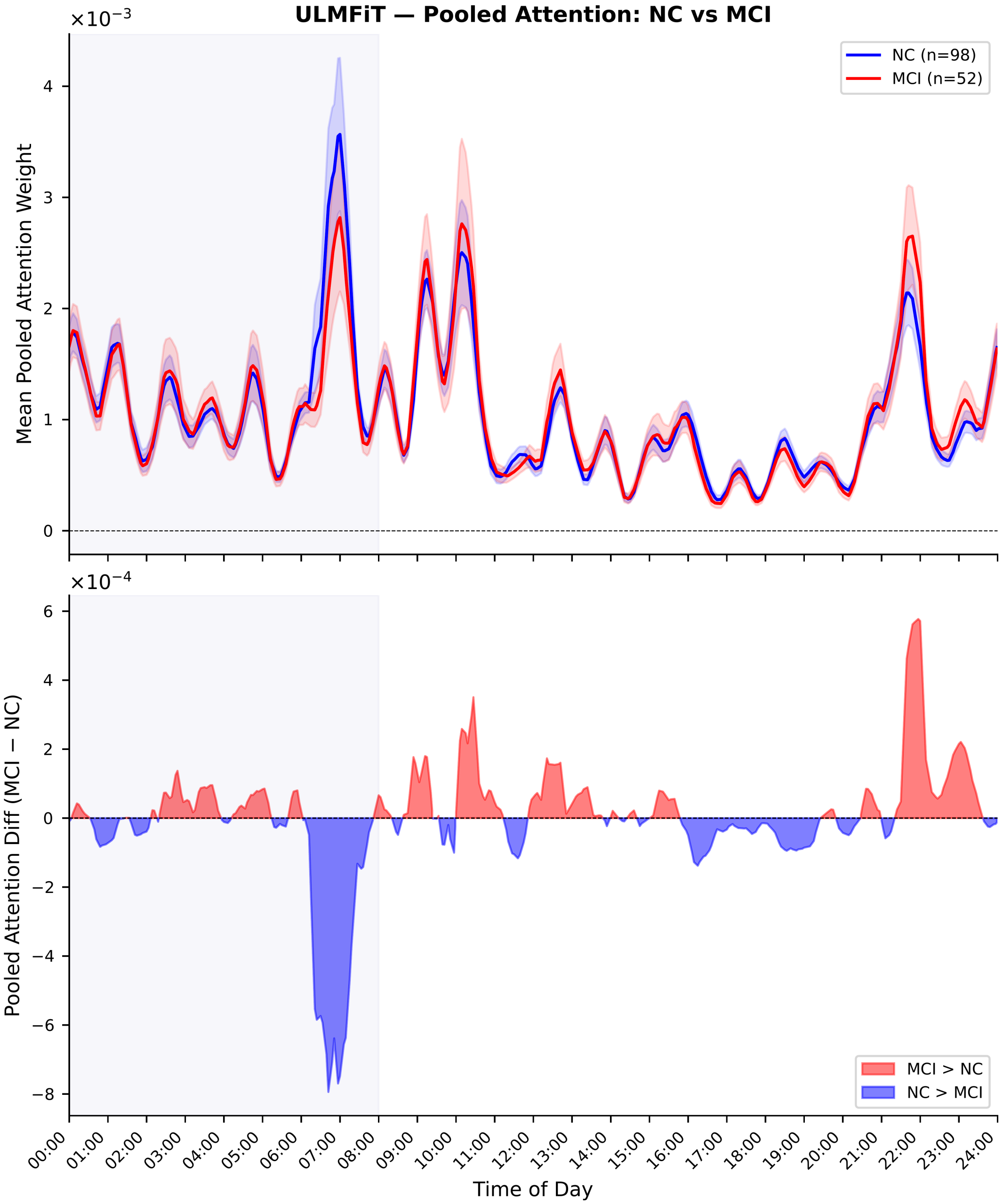

***Figure S1b. Circadian pooled attention profile and class difference for the ULMFiT model.*** *(a) Mean pooled attention weight across the circadian cycle for NC (blue, n=98) and MCI (red, n=52), obtained by averaging attention weights across six days per subject and subsequently across subjects. Shaded regions indicate variability across subjects (±SEM). The group-mean profiles were smoothed using a 30-minute circular moving average. (b) Class-wise difference (MCI − NC), highlighting time intervals where pooled attention differs between groups. Pooled attention exhibits a structured circadian pattern, with increased attention observed during early morning hours (approximately 05:00–08:00) and late evening periods (approximately 21:00–23:00). These peaks occur during the circadian windows corresponding to the sleep–wake transition and sleep onset, as inferred from the mean actigraphy profile. The difference plot (panel b) reveals that NC exhibits higher pooled attention during the early morning peak, while MCI shows relatively higher attention during late evening windows; differences are on the order of $10^{-4}$ and should be interpreted descriptively.*

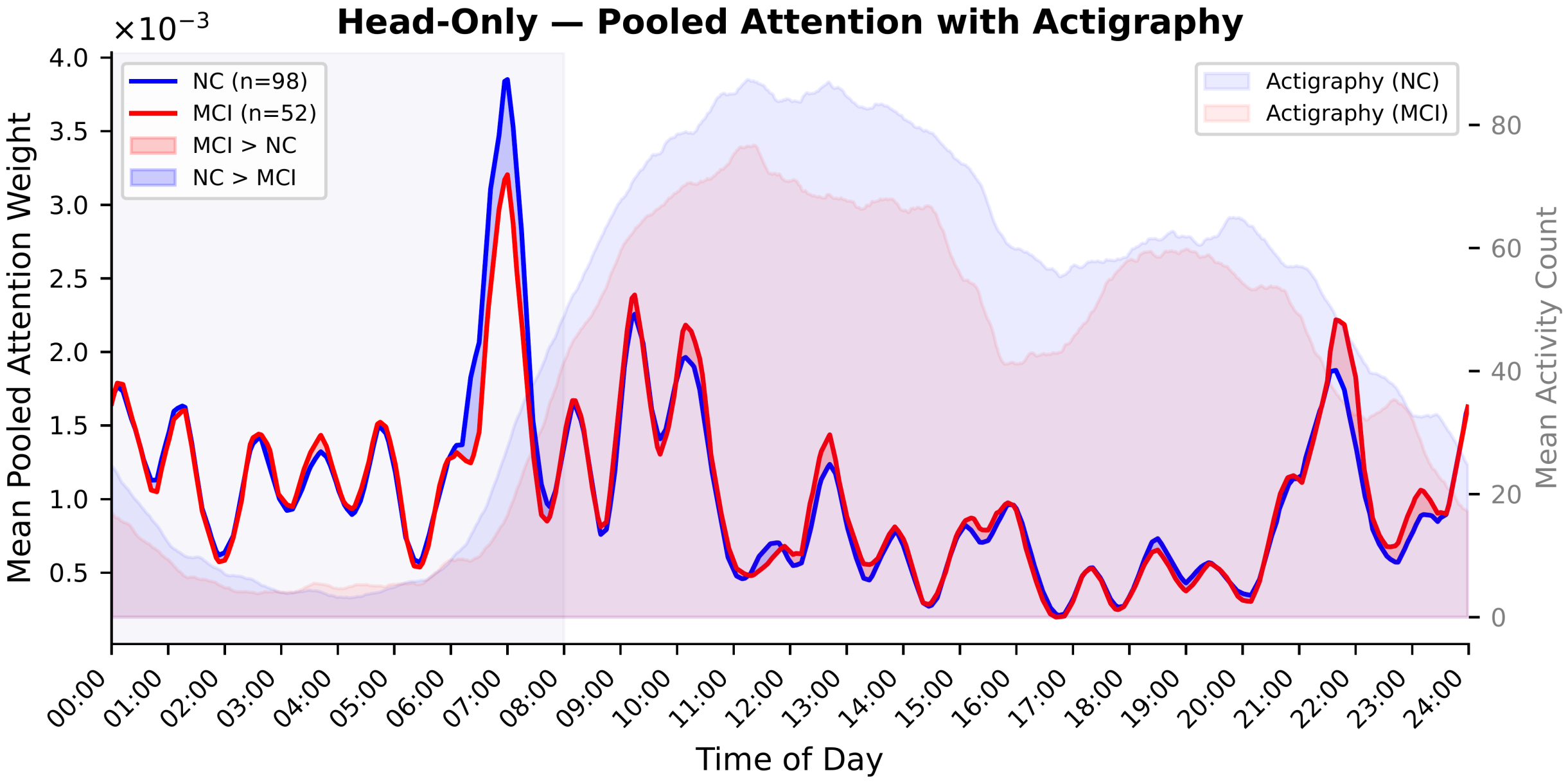

***Figure S2. Pooled attention overlaid with actigraphy profiles - Head-Only (HO) model.*** *Circadian pooled attention profiles for NC (blue) and MCI (red) are shown over the mean actigraphy signals (transparent shaded areas, right axis) across the 24-hour cycle. Pooled attention weights (left axis) are obtained from the learned attention pooling layer of the HO model and averaged across subjects and days, with temporal smoothing (30-minute rolling average); shaded regions reflect class difference at each time point, with blue indicating higher pooled attention for the NC subjects and red for the MCI. Actigraphy traces represent the corresponding mean activity counts per class. Increased weighting observed during early morning hours and late evening periods, at intervals typically corresponding to sleep-wake transition and sleep onset.*

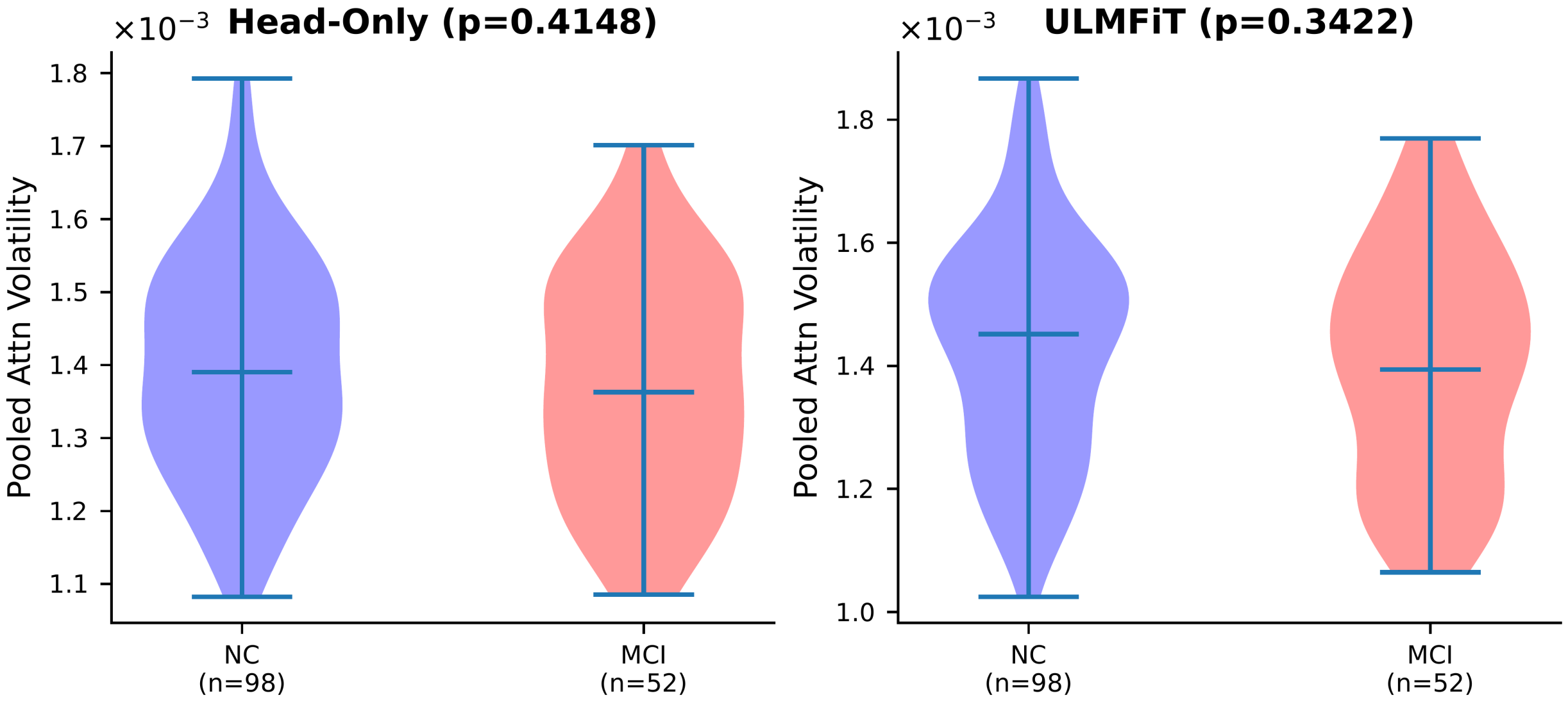

***Figure S3. Day-to-day variability of pooled attention - HO and ULMFiT models.*** *Distribution of subject-level pooled attention volatility, defined as the mean across circadian minutes of the cross-day standard deviation of pooled attention weights. Violin plots are shown separately for NC (blue, n=98) and MCI (red, n=52) subjects for the HO model (left) and the ULMFiT model (right). The horizontal center bars show the medians, and the end bars mark the minimum and maximum. No statistically significant differences between NC and MCI are observed in this volatility measure in either model (HO:* $p = 0.4148$*; ULMFiT:* $p = 0.3422$*, Two-sided Mann–Whitney U test), suggesting that overall temporal variability of pooled attention is comparable across classes.*

These results indicate that class differences observed in pooled attention profiles (Figures S1a–S2) are unlikely to be driven by differences in global temporal variability between groups alone, but rather reflect differences in the temporal distribution of attention weights across the circadian cycle. To understand why, consider what high day-to-day volatility would imply: if MCI subjects exhibited substantially more variable attention patterns across the six recording days, that is, if the model weighted different time windows on different days in an inconsistent, subject-specific manner, then the class-averaged attention profiles in Figures S1 and S2 would be unreliable summaries, potentially averaging out meaningful structure or artificially inflating apparent class differences. The absence of such volatility differences ($p > 0.34$ for both models) suggests that the attention profiles are internally consistent across days within each subject, and that the group-level patterns observed, i.e. elevated attention at sleep–wake transition and sleep onset windows, are not artifacts of day-to-day inconsistency but reflect a stable temporal preference of the model.

Additionally, the absence of pronounced volatility differences across subjects is consistent with the methodological choice to aggregate the six recording days into a single folded 24-hour profile. If one class had systematically higher cross-day variance in attention weights, this folding procedure would compress different amounts of information for NC versus MCI, effectively introducing a class-dependent bias into the circadian summaries before any group comparison is made. The comparable volatility levels observed here suggest that this compression is roughly equivalent across groups: both NC and MCI subjects contribute a similarly stable six-day signal to their respective class-averaged profiles, lending support to the validity of the day-averaged representation as an analysis unit.

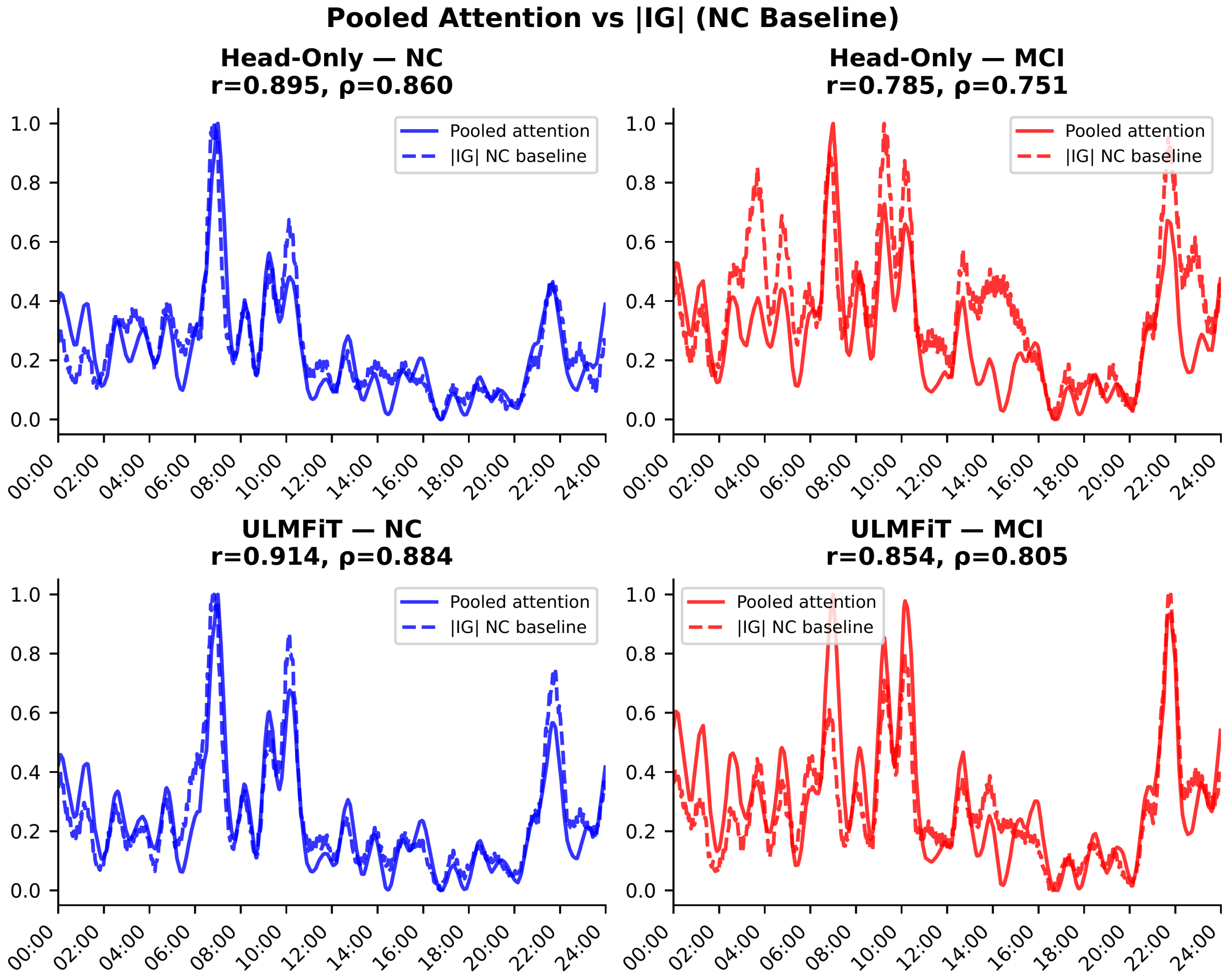

***Figure S4. Correlation between pooled attention and attribution magnitude (|IG|, NC class baseline).*** *Comparison of circadian pooled attention profiles (solid lines) and absolute Integrated Gradients (|IG|, dashed lines) for NC and MCI subjects, shown separately for the HO model (top row) and the ULMFiT model (bottom row). Left panels correspond to NC subjects (blue), and right panels to MCI subjects (red). Curves are averaged across subjects and days and smoothed using a 30-minute rolling average. Reported values indicate Pearson ($r$) and Spearman ($\rho$) correlations between pooled attention and |IG| profiles.*

Across both models and classes, a moderate positive correlation is observed between pooled attention weights and attribution magnitude ($r \approx 0.46$–$0.62$), indicating that temporal regions receiving higher attention tend to also exhibit larger attribution magnitudes under the IG framework. Correlation coefficients computed on smoothed (30-minute rolling average) and min–max normalized profiles are higher ($r \approx 0.79$–$0.91$), reflecting the sensitivity of the measure to the smoothing and normalization choices applied. This convergence suggests that the attention pooling mechanism and the Integrated Gradients framework identify broadly overlapping sets of temporally important regions. Therefore, the time windows the model attends to are, to a substantial degree, the same windows it attributes importance to. This is not a trivial result: pooled attention is a learned weighting derived from the classification head, while IG is a post-hoc attribution computed via path integration from a fixed baseline, and the two quantities are constructed through entirely different computational pathways. Their alignment therefore provides some internal consistency evidence for the temporal patterns identified across both analyses.

However, this correspondence must be interpreted with care. Both quantities are derived from the same underlying model weights and the same input signal, so their agreement does not constitute independent validation. In particular, the correlation captures magnitude agreement only: it does not encode the directional information carried by the signed IG values, which is where the primary interpretability content lies (see Figure S6). Pooled attention and |IG| agreeing on which time windows matter does not imply that they agree on how or why those windows matter, and neither quantity supports causal inference about the relationship between actigraphy features and cognitive status.

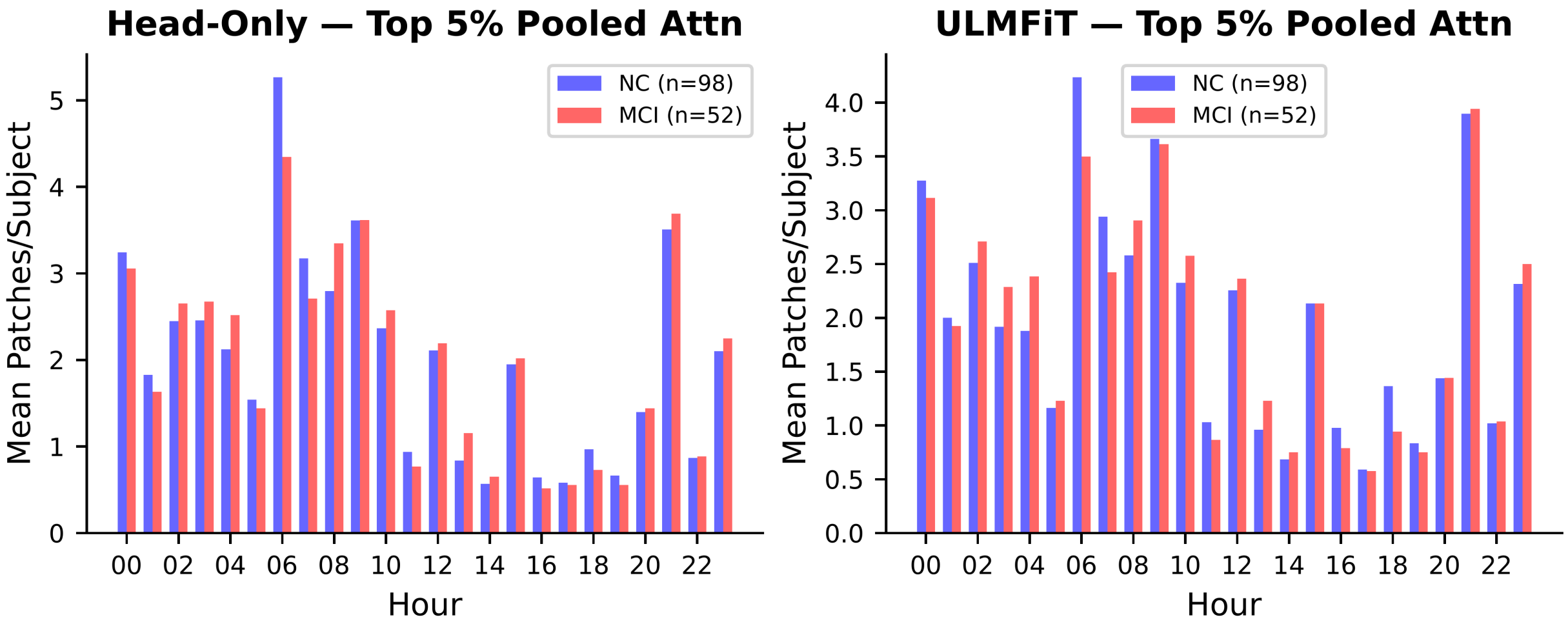

***Figure S5. Distribution of top 5% pooled attention patches across circadian hours for the HO and ULMFiT models.*** *For each subject, the top 5% highest-weighted patches (based on pooled attention) were identified and mapped to their corresponding hour of the day. The plots show the mean number of top-attended patches per subject for each hour, separately for NC (blue, n=98) and MCI (red, n=52), for the HO model (left) and ULMFiT model (right).*

Across both models, top-attended patches are not uniformly distributed across the day, but instead concentrate in specific temporal windows, with prominent peaks in the early morning (approximately 06:00–10:00) and late evening hours. This non-uniform concentration is itself informative: if the model were attending to actigraphy signal indiscriminately, high-attention patches would be distributed roughly evenly across the 24-hour cycle. Their systematic clustering around the sleep–wake transition and sleep onset periods instead suggests that the model has learned to prioritize precisely those circadian windows where rest–activity patterns are most diagnostically relevant, intervals where NC and MCI subjects are known to differ in terms of nocturnal fragmentation and morning arousal timing. These patterns are broadly consistent across NC and MCI subjects, indicating that the temporal focus of the model is a general property of the learned representations rather than a class-specific artifact, though some differences in magnitude at certain hours are observable and warrant cautious descriptive interpretation.

The ULMFiT model exhibits a similar overall temporal structure to the HO model, with slightly more balanced distributions across hours. This may reflect the fact that partial encoder fine-tuning redistributes some of the representational capacity of the model. Rather than relying on a frozen encoder's pre-existing patch importance hierarchy, ULMFiT adapts the encoder weights to the target cohort, potentially spreading attention across a somewhat wider set of informative windows. These differences should be interpreted descriptively in the absence of formal statistical testing.

Overall, the classifier preferentially assigns high attention weights to a small subset of temporal segments, while most time points receive relatively low pooled attention weight. As pooled attention reflects the weighting applied in the classification head rather than a direct measure of input-output influence, these patterns should be understood as indicative of model focus, and interpreted alongside the attribution analyses in Section S2 rather than in isolation.

# Section S2 — Attribution Analysis

The figures in this section present complementary attribution analyses designed to characterize the temporal regions of the actigraphy signal that contribute most to the model's classification decisions. Two distinct methods are employed: Integrated Gradients (IG), and occlusion analysis. Each method captures a different aspect of model behavior: IG provides a path-integrated, global attribution that accounts for non-linearities, and occlusion directly measures the effect of removing each temporal window on the model output. Together, these methods form a two-method framework whose convergence across methods strengthens confidence in the identified temporal patterns.

All attribution analyses in this section refer to the Head-Only (HO) model unless otherwise stated.

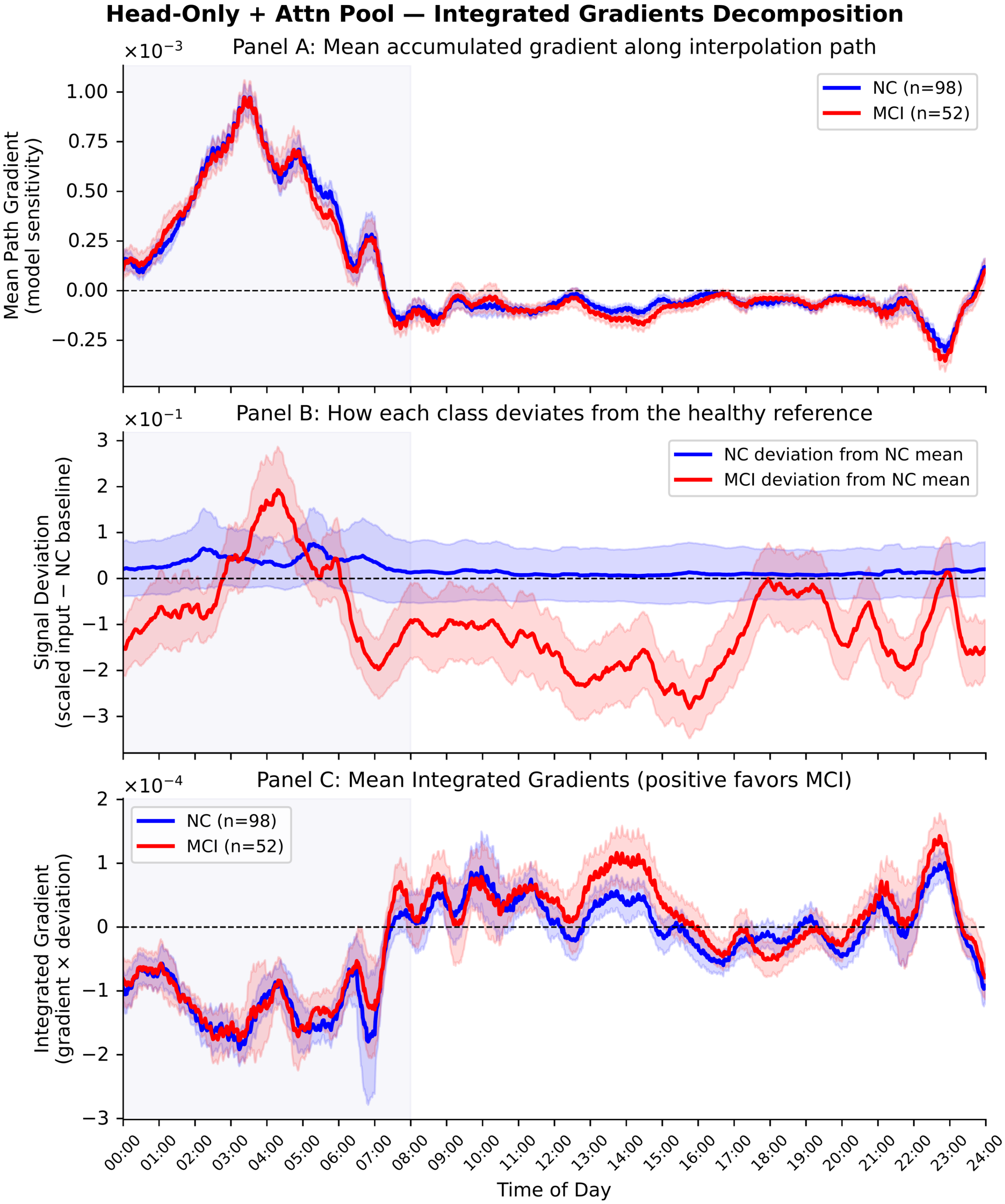

***Figure S6. Integrated Gradients decomposition of circadian attribution (HO model).*** *(a) Mean accumulated gradient along the interpolation path (100 steps) (model sensitivity) for NC (blue, n=98) and MCI (red, n=52), showing how changes in the input at each time point influence the model output. Shaded regions represent the standard error of the mean (SEM) across subjects, and curves are smoothed using a 30-minute rolling average. (b) Signal deviation from the NC baseline (scaled input − NC mean), illustrating how each class differs from the healthy reference across the circadian cycle. (c) Integrated Gradients (IG), representing the signed contribution of each time point to the model prediction (positive values indicate contributions toward the MCI class). A consistent sign inversion is observed between nighttime and daytime periods, with predominantly negative IG values during early morning*

*hours and positive values during daytime and late evening, indicating that the contribution of activity patterns to the model output depends jointly on both the direction of deviation from baseline and the local sensitivity of the model.*

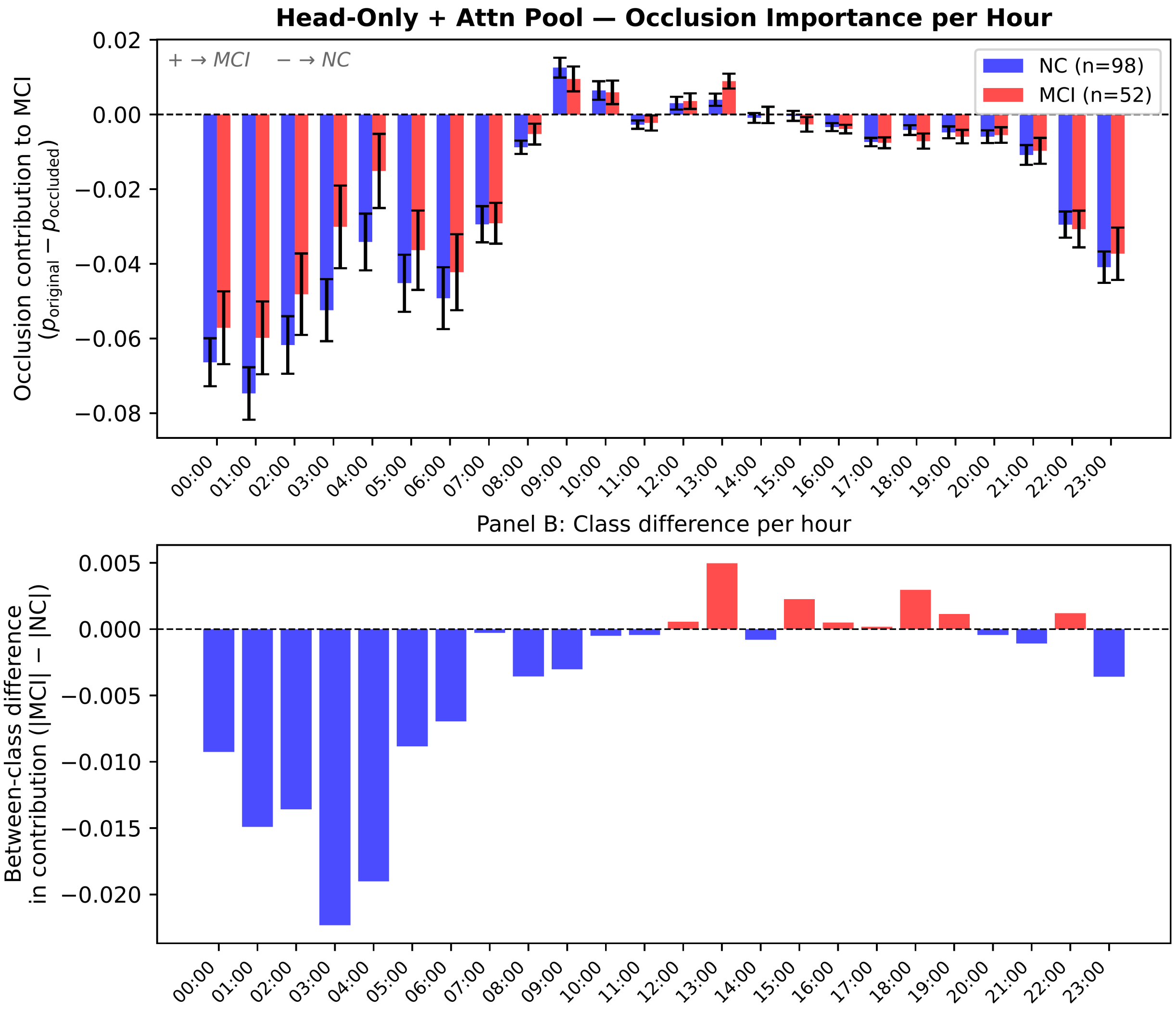

***Figure S7. Occlusion-based temporal importance across the circadian cycle (HO model).*** *Each 1-hour clock-time window was set to a quiescent (scaled-zero) state across all recording days, and its signed contribution to the prediction was measured as Δ = p_original − p_occluded. This quantity uses the same polarity as the Integrated Gradients attribution (Fig. 4C, main): positive values denote a window whose presence contributes toward an MCI classification (occluding it lowers the predicted MCI probability), and negative values a window that contributes toward NC (occluding it raises the predicted MCI probability). (a) Mean change in model prediction following hour-wise occlusion (prediction_original − prediction_occluded) for NC (blue, n=98) and MCI (red, n=52). Error bars represent the standard error of the mean (SEM) across subjects. (b) Class-wise difference in occlusion importance (|MCI| − |NC|), highlighting time windows where the contribution to the model prediction differs between groups. The difference was most negative at 03:00–04:00 (−0.0223).*